\documentclass[a4paper,fleqn]{cas-sc}

\usepackage[numbers]{natbib}

\def\tsc#1{\csdef{#1}{\textsc{\lowercase{#1}}\xspace}}
\tsc{WGM}
\tsc{QE}
\tsc{EP}
\tsc{PMS}
\tsc{BEC}
\tsc{DE}

\begin{document}
\let\WriteBookmarks\relax
\def\floatpagepagefraction{1}
\def\textpagefraction{.001}
\shorttitle{Adaptive Asymmetric Loss Balancing for PINNs}
\shortauthors{B. Duffus et~al.}

\title [mode = title]{Adaptive Asymmetric Loss Balancing for Physics-Informed Neural Networks}                    
\author[1,2,3,4]{Ben Duffus}[%
                        auid=000,bioid=1,
                        orcid=0009-0002-2158-3930]
\cormark[1]
\ead{b.duffus@qut.edu.au}

\credit{Conceptualisation, Formal Analysis, Investigation, Methodology, Software, Visualisation, Writing - Original draft preparation, Writing - Review \& Editing}

\affiliation[1]{organization={School of Electrical Engineering and Robotics, Queensland University of Technology},
                city={Brisbane},
                state={Queensland},
                country={Australia}}

\author[1,2]{Simon Denman}[orcid=0000-0002-0983-5480]

\credit{Conceptualisation, Funding Acquisition, Supervision, Writing - Review \& Editing}

\affiliation[2]{organization={Centre for Data Science, Queensland University of Technology},
                city={Brisbane},
                state={Queensland},
                country={Australia}}

\author[1,2]{Ethan Goan}[orcid=0000-0002-3328-2054]

\affiliation[3]{organization={Data61, Commonwealth Scientific and Industrial Research Organisation (CSIRO)},
                city={Eveleigh},
                state={New South Wales}, 
                country={Australia}}

\credit{Conceptualisation, Supervision, Writing - Review \& Editing}
                           
\author[4]{Matthew J. Aburn}[orcid=0000-0002-0363-2586]

\credit{Conceptualisation, Funding Acquisition, Supervision, Writing - Review \& Editing}

\affiliation[4]{organization={WearOptimo},
                city={Brisbane},
                state={Queensland}, 
                country={Australia}}

\cortext[cor1]{Corresponding author}

\begin{abstract}
Physics-informed neural networks (PINNs) enforce physical laws by minimising a composite loss function; however, the loss terms (the PDE residual, boundary and initial conditions, and observational data) may produce gradients that differ by orders of magnitude and point in conflicting directions. Motivated by these issues, we propose an adaptive loss balancing scheme named Gradient-Signal Progressive Weighting (GSPW), which treats PINN training as asymmetric multi-task optimisation. The PDE residual is the designated primary objective, while each auxiliary constraint is modulated by the product of two independent signals: (i) gradient-norm scale calibration, and (ii) a gradient self-consistency gate. We evaluate GSPW against state-of-the-art adaptive loss balancing and resampling schemes on the 22-problem PINNacle benchmark with fixed hyperparameters. GSPW achieves the lowest mean $\ell_2$ relative error and the best average rank, while requiring roughly half the training time of the nearest accuracy-matched competitors. GSPW's gains are problem-dependent and reach an order of magnitude gain on a subset of benchmarks, while remaining comparable on the rest. However, no statistically significant global difference (i.e., when pooling results from all problems) emerges among the tested methods and no scheme surpasses the uniform-weighted baseline on every problem. 
\end{abstract}


\maketitle

\section{Introduction}
Partial differential equations (PDEs) underpin the quantitative description of physical phenomena across the natural sciences and engineering, from fluid dynamics and heat transfer to electromagnetics and quantum mechanics \cite{morton_numerical_2005}. Numerically solving PDEs has traditionally relied on mesh-based discretisations such as finite difference \cite{mingham_introductory_2013}, finite element \cite{reddy_introduction_2019}, and finite volume \cite{eymard_finite_2000} methods. While these methods are mature and highly accurate, they suffer from various limitations. For example, constructing meshes is computationally costly in complex geometries, the curse of dimensionality can render high-dimensional problems intractable, and incorporating observational data into a governing model may require bespoke and often ill-posed formulations.
 
\begin{figure}[pos=h]
	\centering
	\includegraphics[width=.9\textwidth]{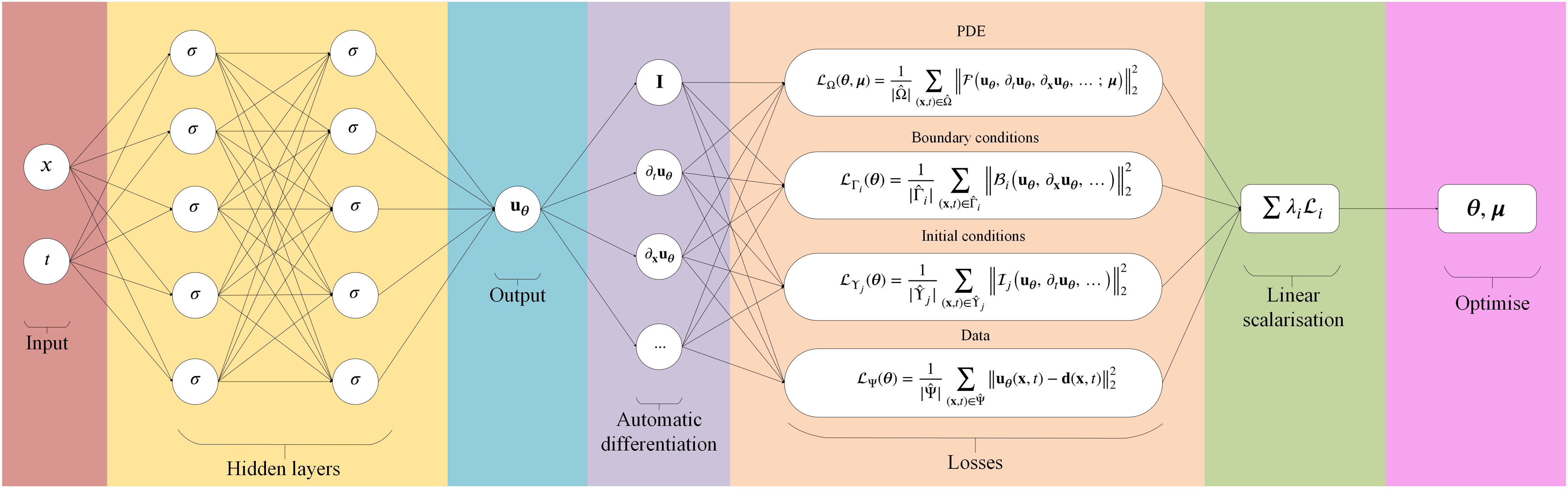}
	\caption{Layout of a vanilla-PINN with two hidden layers and five neurons per layer. A fully-connected feed-forward neural network $\boldsymbol{\theta}$ accepts space and time coordinates $(\mathbf{x},t)$ as inputs, and finds an approximate solution $\mathbf{u}_{\boldsymbol{\theta}}$. The derivatives of $\mathbf{u}_{\boldsymbol{\theta}}$ with respect to $(\mathbf{x},t)$ are then found by automatic differentiation and incorporated into the residuals of the PDE and its other constraints. Each of these terms are weighted by a coefficient via linear scalarisation. Both the parameters of $\boldsymbol{\theta}$ and the parameters of the PDE, $\boldsymbol{\mu}$, may be simultaneously optimised by minimising the loss function.}
	\label{FIG:PINN}
\end{figure}

Physics-informed neural networks (PINNs) have emerged as a promising alternative to these traditional methods. PINNs use neural networks to represent and solve the equations that govern physical systems \cite{karniadakis_physics-informed_2021, cuomo_scientific_2022}. Early work demonstrated that neural networks can solve ordinary and partial differential equations \cite{lagaris_artificial_1998}, and this work was build upon to create the modern PINN formulation of Raissi et al. \cite{raissi_physics-informed_2019}, which approximates PDE solutions by a neural network whose parameters are obtained by minimising a composite loss. This loss penalises any violation of the governing PDE at a set of collocation points, while additional terms enforce the boundary and initial conditions. If observational data is available, a data-misfit term anchors the network to these data. The differential operators are evaluated through automatic differentiation, which yields a mesh-free solver in which forward and inverse problems are cast as optimisation problems within a common framework \cite{raissi_physics-informed_2019, karniadakis_physics-informed_2021} (see Figure \ref{FIG:PINN}). There has been rapid adoption of PINNs across domains \cite{cuomo_scientific_2022, hao_physics-informed_2023}, including the inference of hidden fluid mechanics from sparse data \cite{raissi_hidden_2020}, high-speed compressible flows \cite{mao_physics-informed_2020}, the incompressible Navier-Stokes equations \cite{jin_nsfnets_2021}, heat transfer \cite{cai_physics-informed_2021}, and cardiac electrophysiology \cite{sahli_costabal_physics-informed_2020}. This wide spread adoption has led to a broad ecosystem of software and methodological extensions, such as general-purpose libraries \cite{lu_deepxde_2021}, operator-learning architectures that amortise the solution of parametric PDE families \cite{lu_learning_2021}, domain-decomposition variants \cite{jagtap_conservative_2020, jagtap_adaptive_2020}, variational and gradient-enhanced formulations \cite{kharazmi_hp-vpinns_2021, yu_gradient-enhanced_2022}, and extensions to fractional operators \cite{pang_fpinns_2019}.
 
Despite these successes, PINNs remain difficult to train, and a growing body of work has characterised the failure modes that arise, even on seemingly elementary problems \cite{krishnapriyan_characterizing_2021, wang_understanding_2021, fuks_limitations_2020}. Several distinct pathologies have been identified, such as:
\begin{enumerate}
    \item The optimisation landscape may become increasingly stiff as the contribution of the residual increases, which may cause gradient descent to stall in sharp, poorly conditioned regions \cite{krishnapriyan_characterizing_2021}. \\
    \item Neural networks tend to show a spectral bias toward low-frequency functions. This can impede the resolution of multi-scale and high-frequency solutions \cite{rahaman_spectral_2019, wang_eigenvector_2021}. \\
    \item Analyses through the lens of the neural tangent kernel \cite{jacot_neural_2018} have shown that the different terms of the composite loss can converge at markedly different rates \cite{wang_when_2022}.
\end{enumerate}
A unifying theme runs through these diagnoses; PINNs are multi-objective in nature and the gradients of the constituent loss terms can differ by several orders of magnitude and frequently point in conflicting directions \cite{wang_understanding_2021, maddu_inverse_2022}. The optimiser is implicitly biased toward whichever objective dominates the gradient signal when the loss terms are combined with fixed weights.

Optimising several objectives simultaneously is not unique to PINNs and has been studied extensively in the broader deep learning literature \cite{caruana_multitask_1997, ruder_overview_2017, crawshaw_multi-task_2020, vandenhende_multi-task_2022}. When a single network is trained on multiple tasks, naively summing the per-task losses tends to favour tasks with larger or faster-decaying gradients. Adaptively balancing the loss terms offers a possible solution and this has been an active area of research. Kendall et al. \cite{kendall_multi-task_2018} derive task weights from a probabilistic model of homoscedastic uncertainty, GradNorm tunes weights so that the gradient magnitudes of the tasks are balanced over the course of training \cite{chen_gradnorm_2018}, while dynamic weight averaging \cite{liu_end--end_2019} and dynamic task prioritisation\cite{guo_dynamic_2018} modulate the weights according to the relative rate of loss reduction or task difficulty. A second family of solutions searches for a Pareto-stationary point and manipulates the gradients directly. Sener and Koltun \cite{sener_multi-task_2018} apply the multiple-gradient descent algorithm \cite{desideri_multiple-gradient_2012} to find a common descent direction. Other methods seek to recover diverse points along the Pareto front \cite{lin_pareto_2019}, or remove destructive interference by projecting conflicting gradients onto each other's normal planes \cite{yu_gradient_2020}, or bound the worst-case task degradation \cite{liu_conflict-averse_2021}, or allocate the joint update using a bargaining-game formulation \cite{navon_multi-task_2022}. 
 
Adaptive loss balancing has also become an active area of research for PINNs, which has resulted in several families of methods. Gradient-based methods update the loss weights using the magnitudes of the back-propagated gradients; for example, the learning-rate annealing scheme of Wang et al. \cite{wang_understanding_2021} rescales the boundary terms so that their gradients match those of the residual, and the inverse Dirichlet weighting of Maddu et al. \cite{maddu_inverse_2022} suppresses stiff objectives by balancing the variance of each term's gradient. Another family are the Kernel-theoretic methods, which determine weights using the eigenstructure of the neural tangent kernel to equalise the convergence rates of the loss components \cite{wang_when_2022}. Another approach are the self-adaptive PINNs of McClenny and Braga-Neto \cite{mcclenny_self-adaptive_2023}, which update per-point weights using gradient ascent to emphasise regions where the residual is hardest to satisfy. Other schemes balance loss terms by their relative progress or by explicit multi-objective criteria, and these methods include the relative-loss balancing of ReLoBRaLo \cite{bischof_multi-objective_2025}, the self-adaptive loss-balanced PINNs of Xiang et al. \cite{xiang_self-adaptive_2022}, and the optimally weighted formulation of van der Meer et al. \cite{van_der_meer_optimally_2022}. Another line of work enforces the boundary and data conditions through augmented-Lagrangian or equality-constrained formulations rather than soft penalties \cite{basir_physics_2022}. All these different methods can improve the robustness of PINN training, but they also expose a recurring set of trade-offs: gradient-magnitude heuristics are sensitive to the stochastic noise of mini-batch and collocation-point estimates; kernel-based weights are informative but computationally expensive at scale; and, pointwise schemes introduce many additional parameters which can destabilise training. Furthermore, these methods are often tested on a narrow collection of problems, which makes fair comparison across the field difficult \cite{hao_pinnacle_2024}.

In this paper we propose that adaptive loss balancing for PINNs can be treated as a case of a asymmetric multi-task optimisation, whereby the PDE residual is treated as the primary objective, while all other losses are treated as auxiliary constraints. Through this lens we present our own adaptive loss balancing method, Gradient-Signal Progressive Weighting (GSPW). The rest of this paper is organised as follows: we first provide a brief introduction to PINNs in Section \ref{sec:pinns}; asymmetric multi-task optimisation and GSPW are then introduced in Section \ref{sect:GSPW}; Section \ref{sect:benchmarking} then details the PINNacle benchmarking suite on which we test GSPW against several state-of-the-art adaptive loss balancing methods (which are also introduced in this section); the results of our experiments on the PINNacle suite, along with ablation studies of GSPW, are presented and discussed in Section \ref{sect:results}; finally, a summary is provided in Section \ref{sect:conclusion}.
\section{Physics-Informed Neural Networks}
\label{sec:pinns}
PINNs \cite{raissi_physics-informed_2019} treat the governing equations of a physical system as soft constraints on a neural network, so that the network itself becomes a mesh-free, end-to-end differentiable surrogate for the solution of a PDE. By encoding known physical laws as an implicit prior, PINNs can approximate PDEs of considerable complexity with little or no labelled data \cite{raissi_physics-informed_2019, karniadakis_physics-informed_2021}.
 
Consider a general parametrised, non-linear PDE posed on a spatial domain $\Omega \subseteq \mathbb{R}^{d}$ over a time interval $\mathcal{T} = [0, T]$, together with its boundary and initial constraints:
\begin{align}
    \mathcal{F}\!\left(\mathbf{u},\, \partial_{t}\mathbf{u},\, \partial_{\mathbf{x}}\mathbf{u},\, \partial^{2}_{\mathbf{x}}\mathbf{u},\, \dots\, ;\, \boldsymbol{\mu}\right) &= \mathbf{0}, & (\mathbf{x}, t) &\in \Omega \times \mathcal{T}, \label{eq:pde} \\
    \mathcal{B}_{i}\!\left(\mathbf{u},\, \partial_{\mathbf{x}}\mathbf{u},\, \partial^{2}_{\mathbf{x}}\mathbf{u},\, \dots\right) &= \mathbf{0}, & (\mathbf{x}, t) &\in \Gamma_{i} \times \mathcal{T}, \label{eq:bc} \\
    \mathcal{I}_{j}\!\left(\mathbf{u},\, \partial_{t}\mathbf{u},\, \partial^{2}_{t}\mathbf{u},\, \dots\right) &= \mathbf{0}, & \mathbf{x} &\in \Omega,\ t = 0, \label{eq:ic}
\end{align}
where $\mathbf{x}$ is the spatial coordinate, $t$ denotes time, and $\mathbf{u}(\mathbf{x}, t)$ is the sought solution. $\mathcal{F}$ is the residual of the governing equation, containing the differential operators (i.e.\ $\partial_{t}\mathbf{u}$, $\partial_{\mathbf{x}}\mathbf{u}$, \dots); the $n$ operators $\{\mathcal{B}_{i}\}$ impose the boundary conditions on the boundary segments $\Gamma_{i} \subseteq \partial\Omega$; and the $m$ operators $\{\mathcal{I}_{j}\}$ impose the initial conditions at $t = 0$. The vector $\boldsymbol{\mu} = [\mu_{1}, \mu_{2}, \dots]$ are the parameters of the PDE. In the forward setting, $\boldsymbol{\mu}$ is fixed and only the solution $\mathbf{u}$ is unknown, whereas in the inverse setting, $\boldsymbol{\mu}$ is unknown and must also be recovered \cite{raissi_physics-informed_2019}. The solution is parametrised by a neural network $\mathbf{u}_{\boldsymbol{\theta}}(\mathbf{x}, t)$ with trainable weights and biases $\boldsymbol{\theta}$. The network uses the coordinates $(\mathbf{x}, t)$ as its input and, by the universal approximation theorem \cite{hornik_universal_1990}, can represent $\mathbf{u}$ to arbitrary accuracy (for continuous functions in the infinite-width limit). 
 
Each constraint is applied over a set of collocation points sampled from the respective domain. Writing $\hat{\Omega}$, $\hat{\Gamma}_{i}$, $\hat{\Upsilon}_{j}$ and $\hat{\Psi}$ for the sampled point sets associated with the residual, boundary, initial and (optional) data terms (respectively), the individual objectives are,
\begin{align}
    \mathcal{L}_{\Omega}(\boldsymbol{\theta}, \boldsymbol{\mu}) &= \frac{1}{|\hat{\Omega}|} \sum_{(\mathbf{x}, t) \in \hat{\Omega}} \left\lVert \mathcal{F}\!\left(\mathbf{u}_{\boldsymbol{\theta}},\, \partial_{t}\mathbf{u}_{\boldsymbol{\theta}},\, \partial_{\mathbf{x}}\mathbf{u}_{\boldsymbol{\theta}},\, \dots\, ;\, \boldsymbol{\mu}\right) \right\rVert_{2}^{2}, \label{eq:loss_pde} \\
    \mathcal{L}_{\Gamma_{i}}(\boldsymbol{\theta}) &= \frac{1}{|\hat{\Gamma}_{i}|} \sum_{(\mathbf{x}, t) \in \hat{\Gamma}_{i}} \left\lVert \mathcal{B}_{i}\!\left(\mathbf{u}_{\boldsymbol{\theta}},\, \partial_{\mathbf{x}}\mathbf{u}_{\boldsymbol{\theta}},\, \dots\right) \right\rVert_{2}^{2}, \label{eq:loss_bc} \\
    \mathcal{L}_{\Upsilon_{j}}(\boldsymbol{\theta}) &= \frac{1}{|\hat{\Upsilon}_{j}|} \sum_{(\mathbf{x}, t) \in \hat{\Upsilon}_{j}} \left\lVert \mathcal{I}_{j}\!\left(\mathbf{u}_{\boldsymbol{\theta}},\, \partial_{t}\mathbf{u}_{\boldsymbol{\theta}},\, \dots\right) \right\rVert_{2}^{2}, \label{eq:loss_ic} \\
    \mathcal{L}_{\Psi}(\boldsymbol{\theta}) &= \frac{1}{|\hat{\Psi}|} \sum_{(\mathbf{x}, t) \in \hat{\Psi}} \left\lVert \mathbf{u}_{\boldsymbol{\theta}}(\mathbf{x}, t) - \mathbf{d}(\mathbf{x}, t) \right\rVert_{2}^{2}, \label{eq:loss_data}
\end{align}
where $\mathbf{d}(\mathbf{x}, t)$ returns the measured value at a coordinate and $\lVert \cdot \rVert_{2}$ is the Euclidean norm.
 
Trained jointly, these terms constitute a multi-objective optimisation problem \cite{caruana_multitask_1997, sener_multi-task_2018},
\begin{equation}
    \boldsymbol{\mathcal{L}}(\boldsymbol{\theta}, \boldsymbol{\mu}) = \left( \mathcal{L}_{\Omega},\ \mathcal{L}_{\Gamma_{1}}, \dots, \mathcal{L}_{\Gamma_{n}},\ \mathcal{L}_{\Upsilon_{1}}, \dots, \mathcal{L}_{\Upsilon_{m}},\ \mathcal{L}_{\Psi} \right)^{\!\top},
    \label{eq:moo}
\end{equation}
whose components are often in conflict. In practice this vector objective is reduced to a single scalar loss by linear scalarisation,
\begin{equation}
    \mathcal{L}(\boldsymbol{\theta}, \boldsymbol{\mu}) = \sum_{i=1}^{N_{\mathcal{L}}} \lambda_{i}\, \mathcal{L}_{i}(\boldsymbol{\theta}, \boldsymbol{\mu}), \qquad \lambda_{i} \in \mathbb{R}_{>0},
    \label{eq:scalarisation}
\end{equation}
where $N_{\mathcal{L}} = n + m + 2$ is the total number of terms and $\lambda_{i}$ are scalar weights. The network parameters $\boldsymbol{\theta}$ (and, in the inverse problem, the PDE parameters $\boldsymbol{\mu}$) are then obtained by minimising Equation \eqref{eq:scalarisation} with a gradient-based optimiser \cite{raissi_physics-informed_2019}.
 
The scalarisation weights $\lambda_{i}$ are crucial for stably training reliable PINNs. Each residual inherits the physical units of its operator, so the back-propagated gradients of the various terms can differ by several orders of magnitude, which gives rise to gradient pathologies \cite{wang_understanding_2021, wang_when_2022}. An imbalanced choice of $\lambda_{i}$ steers the optimiser toward the terms that are easiest to reduce and can yield solutions that optimise one term, while neglecting the others. Tuning $\lambda_{i}$ by hand becomes intractable as $N_{\mathcal{L}}$ grows, and any static choice is unable to track the relative difficulty of the terms as it evolves over training. These observations motivate adaptive loss-balancing schemes that select the weights $\lambda_{i}$ automatically and varying them dynamically, which is the focus of our work.

\section{A Novel Adaptive Framework for Physics-Informed Loss Balancing}
\label{sect:GSPW}
We present Gradient Signal Progressive Weighting (GSPW), a fully self-calibrating method for adaptively balancing the competing terms of a PINN loss function. GSPW treats PINN loss balancing as an instance of asymmetric multi-task optimisation, as the PDE residual term forms the basis of the solution while the remaining terms act as anchoring constraints. GSPW combines two independent signals, (i) gradient-norm scale calibration, and (ii) gradient self-consistency gating, into a single effective weight per auxiliary task. 

\subsection{PINN Loss Balancing as Asymmetric Multi-Task Optimisation}
Consider a network $\mathbf{u}_\theta$ with shared parameters $\boldsymbol{\theta}$. We write the asymmetric composite loss as a designated primary term plus $K$ weighted auxiliaries,
\begin{equation}
    \mathcal{L}_{\mathrm{total}}(t_n) = \mathcal{L}_{\mathrm{pri}} + \sum_{k=1}^{K} w_k(t_n)\, \mathcal{L}_{\mathrm{aux}}^{(k)},
    \label{eq:total_loss}
\end{equation}
where all terms are functionals of the same network output. The symmetric multi-task literature treats every term equally \cite{sener_multi-task_2018}, but the PINN setting differs in two important ways. Firstly, the PDE residual is the physical law the network must satisfy and it defines the admissible solution set. Thus it is the core training objective (i.e., the primary loss $\mathcal{L}_{\mathrm{pri}}$), while the boundary and initial conditions (and optionally, observed data) constrain this objective by selecting an element from the admissible solutions (and are thus auxiliary losses $\mathcal{L}_{\mathrm{aux}}^{(k)}$). Secondly, gradient conflict between terms is not always pathological. In symmetric multi-task learning, inter-task conflict signals a trade-off \cite{yu_gradient_2020, liu_conflict-averse_2021}; for PINNs however, a constraint that opposes the residual gradient may be the constraint pulling the network away from a spurious minimiser of the residual that violates the boundary/initial conditions (or observed data).

We thus define the primary loss as the aggregated residual over the $P$ governing equations, $\mathcal{L}_{\mathrm{pri}} = \sum_{p=1}^{P}\mathcal{L}_{\mathrm{res}}^{(p)}$ (e.g. the three momentum/continuity terms of an incompressible Navier-Stokes system are grouped into one primary term). Each boundary, initial, periodic, or point constraint is then treated as an individual auxiliary term. This primary/auxiliary grouping is the only PDE-dependent decision and everything downstream operates on the resulting $\{\mathcal{L}_{\mathrm{pri}}, \mathcal{L}_{\mathrm{aux}}^{(1)},\dots,\mathcal{L}_{\mathrm{aux}}^{(K)}\}$.

\subsection{Gradient-Signal Progressive Weighting}
GSPW computes an effective weight $w_k$ for each auxiliary $k$ as the product of two independent signals (at iteration $t_n$),
\begin{equation}
    w_k(t_n) = \underbrace{R_k(t_n)}_{\text{norm ratio}} \times \underbrace{C_k(t_n)}_{\text{consistency}},
    \label{eq:GSPWweight}
\end{equation}
subject to a two-sided clamp,
\begin{equation}
    w_{\min} \;\leq\; w_k(t_n) \;\leq\; w_{\max}.
    \label{eq:clamp}
\end{equation}
The upper clamp $w_{\max}$ bounds the worst-case amplification to ensure the primary loss is not overwhelmed during training. However, driving any of the auxiliary terms to zero would remove a constraint and could admit a variety of spurious minimisers of the remaining terms. For example, boundary information could never propagate into the interior and the network could collapse onto a trivial solution of the residual operator \cite{krishnapriyan_characterizing_2021}. We therefore floor every constraint with a small positive weight $w_{\min}$. The primary term carries a fixed unit weight, so that the auxiliary weights are interpreted relative to it. The norm-ratio and consistency signals require per-task gradient computation and are amortised over $n_s$ steps, while sharing a single gradient extraction pass. Sections \ref{subsect:norm} and \ref{subsect:consistency} outline the details of each component. 

\subsubsection{Norm Ratio}
\label{subsect:norm}
The losses in Equation \ref{eq:total_loss} generally operate on different numerical scales. This disparity can produce stiff and unbalanced back-propagated gradients that can be a primary PINN failure mode \cite{wang_understanding_2021}. The norm ratio equalises their parameter-space influence,
\begin{equation}
    R_k(t_n) = \mathrm{EMA}_{\beta_n}\!\left[\max\!\left(\frac{\left\| \nabla_{\boldsymbol{\theta}} \mathcal{L}_{\mathrm{pri}} \right\|_2}{\max\!\left(\left\| \nabla_{\boldsymbol{\theta}} \mathcal{L}_{\mathrm{aux}}^{(k)} \right\|_2, \; \bar{g}_k(t_n), \; \epsilon\right)}, \; \epsilon_r\right)\right],
    \label{eq:NormRatio}
\end{equation}
where $\epsilon \ll 1$ is a small constant guarding against vanishing denominators, $\epsilon_r \in (0, 1]$ is a lower bound on the instantaneous ratio, and $\bar{g}_k(t_n)$ is an exponential moving average (EMA) of the auxiliary's historical gradient norm,
\begin{equation}
    \bar{g}_k(t_n) = \beta_g \, \bar{g}_k(t_n-1) + (1 - \beta_g) \, \left\| \nabla_{\boldsymbol{\theta}} \mathcal{L}_{\mathrm{aux}}^{(k)} \right\|_2.
\end{equation}
The two nested $\max(\cdot)$ operators in Equation \ref{eq:NormRatio} bound the ratio from above and below, while the inner $\max$ provides robustness against gradient collapse. If the auxiliary gradient norm drops below its historical average (e.g., due to near-satisfaction, local flatness, or batch noise), then unwanted amplification is prevent by using the historical norm as the floor. $\epsilon$ also safeguards against division by zero. These components address a potential failure mode of naive gradient-norm balancing, where near-zero auxiliary gradients can produce enormous scaling factors. Meanwhile, the outer $\max$ addresses the opposite regime. When an auxiliary's gradient norm exceeds that of the primary (e.g., due to stiff boundary gradients early in training), the floor $\epsilon_r$ ensures that each constraint maintains a minimum influence. 
 
This signal is related to GradNorm's gradient normalisation \cite{chen_gradnorm_2018}, but differs in three key respects: firstly, it normalises to the primary task's gradient norm rather than to a cross-task average; secondly, it is bounded on both sides; finally, it serves purely as a scale calibration layer, as it does not attempt to balance training rates or resolve conflicts.

\subsubsection{Consistency}
\label{subsect:consistency}
We hypothesise that an auxiliary loss is only useful if it provides a coherent directional signal. The consistency gate measures how stable an auxiliary's gradient direction is across consecutive measurement steps,
\begin{equation}
    C_k(t_n) = \mathrm{EMA}_{\beta_c}\!\left[\max\!\left(\cos\!\left( \nabla_{\boldsymbol{\theta}} \mathcal{L}_{\mathrm{aux}}^{(k)}\big|_{t_n}, \; \nabla_{\boldsymbol{\theta}} \mathcal{L}_{\mathrm{aux}}^{(k)}\big|_{t_n-n} \right), \; \epsilon_c \right)\right],
    \label{eq:C_k}
\end{equation}
where $n$ is the measurement interval and $\epsilon_c \geq 0$ is an optional floor. The cosine similarity is,
\begin{equation}
    \cos(\mathbf{a}, \mathbf{b}) = \frac{\mathbf{a} \cdot \mathbf{b}}{\max\left(\|\mathbf{a}\|_2 \, \|\mathbf{b}\|_2,\epsilon\right)}.
    \label{eq:cos}
\end{equation}
The $\max(\cdot)$ operator in Equation \ref{eq:C_k} ensures that auxiliaries with negatively-correlated consecutive gradients (i.e., fluctuating direction) are suppressed to $\epsilon_c$. As in Equation \ref{eq:NormRatio}, $\epsilon$ in Equation \ref{eq:cos} protects against vanishing denominators in the cosine similarity. 
 
The key insight is that a loss with high gradient self-consistency provides a reliable learning signal, regardless of whether it agrees or conflicts with the primary loss, i.e., the direction is stable, so the model can learn from it. A loss with low consistency is noise, and amplifying noise with a large norm ratio could be counterproductive. We illustrate this gating behaviour, and a regime in which it is inactive, in Section \ref{subsect:Ablation}. 
 
During the first $N_0$ measurement steps the cosine EMA has insufficient history to yield a reliable estimate. During the first $N_0$ measurements, the factor is held at its neutral value,
\begin{equation}
    C_k(t_n) = 1, \qquad m(t_n) \leq N_0,
\end{equation}
where $m(t_n)$ is the number of completed measurements, and the consistency EMA is itself initialised at unity so that the hand-off to the measured value at $m(t_n) = N_0 + 1$ is continuous. Every constraint begins at $w_k=1$, which allows every constraint to fully participate from the first iteration, with the norm-ratio signal governing its subsequent influence.

\section{Benchmarking}
\label{sect:benchmarking}
We evaluate GSPW on PINNacle \cite{hao_pinnacle_2024}, a comprehensive benchmark for PINNs, comprising 22 PDE cases (20 forward problems and 2 inverse problems) drawn from heat conduction, fluid dynamics, electromagnetics, and reaction-diffusion systems. The forward suite includes the one- and two-dimensional Burgers' equations, four Poisson problems, four heat equations, three incompressible Navier-Stokes flows, three wave propagation problems, the chaotic Gray-Scott and Kuramoto-Sivashinsky systems, and high-dimensional ($n$-dimensional) Poisson and heat equations. The two inverse problems are reconstructing diffusion coefficient fields for the Poisson and heat equations. The reference solutions were generated by high-fidelity FEM \cite{comsol_comsol_2026} and spectral solvers \cite{driscoll_ta_chebfun_2014}, with mesh convergence verified via Richardson extrapolation to error bounds below $0.1\%$ \cite{hao_pinnacle_2024}.
 
PINNacle is explicitly curated to test four core failure modes of PINN optimisation: (i) complex geometry, (ii) multi-scale phenomena, (iii) nonlinearity, and (iv) high dimensionality \cite{hao_pinnacle_2024, krishnapriyan_characterizing_2021}. Each of these failure modes can cause imbalances between the PDE residual, boundary/initial conditions, and data losses, that induce pathological gradient flows and suboptimal convergence \cite{wang_understanding_2021, wang_when_2022}. Thus, this benchmark is well suited to discriminating between competing weighting strategies without overly rewarding performance on a narrow class of well-conditioned problems. We discuss our statistical methodologies for evaluating on this suite of PDEs in Section \ref{subsect:stat_meth}. 
 
Our base method for comparison is a vanilla-PINN trained with an Adam optimiser \cite{kingma_adam_2015} (with $(\beta_1,\beta_2)=(0.9,0.999)$) and all loss weights set to $1$, as per the default of Hao et al. \cite{hao_pinnacle_2024}. All other tested methods are built upon this base method. To evaluate GSPW's performance against current state-of-the-art adaptive loss balancing and resampling methods, we compare against Learning Rate Annealing (LRA) \cite{wang_understanding_2021}, Neural Tangent Kernel (NTK) \cite{wang_when_2022}, Residual-based Resampling (RAR) \cite{lu_deepxde_2021, wu_comprehensive_2023}, and Relative Loss Balancing with Random Lookback (ReLoBRaLo) \cite{bischof_multi-objective_2025}, whose details are outlined in Sections \ref{subsect:lra}-\ref{subsect:relobralo}. Each method was chosen to represent a different family of adaptive methods: LRA is a gradient based method (and hence, the most direct competitor to GSPW); NTK is a kernel based method; RAR is a resampling based method; and, ReLoBRaLo is a loss based method. LRA, NTK, and RAR are canonical representatives, serving as the default schemes in PINNacle for their respective family \cite{hao_pinnacle_2024}. However, there is no default loss based scheme in PINNacle, and thus ReLoBRaLo was chosen due to its recency and proven performance on the PINNacle suite \cite{bischof_multi-objective_2025}. 

\subsection{Learning Rate Annealing}
\label{subsect:lra}
The LRA scheme \cite{wang_understanding_2021} rescales the contribution of each term using gradient statistics accumulated online during training. Instantaneous weights are computed as the ratio between the largest gradient magnitude of the residual loss $\mathcal{L}_\Omega$ and the mean gradient magnitude of the $i$-th constraint term $\mathcal{L}_i$,
\begin{equation}
    \hat{\lambda}_i(t_n) =
    \frac{\max_{\boldsymbol{\theta}}\left\{\left|\nabla_{\boldsymbol{\theta}}\mathcal{L}_r(\boldsymbol{\theta}_{t_n})\right|\right\}}
    {\overline{\left|\nabla_{\boldsymbol{\theta}}\mathcal{L}_i(\boldsymbol{\theta}_{t_n})\right|}},
    \qquad i = 1, \dots, M,
    \label{eq:lra_lambda_hat}
\end{equation}
where $\overline{|\cdot|}$ denotes the mean over the network parameters, $\theta$. Since these instantaneous estimates are noisy under stochastic optimisation, the applied weights are smoothed via an exponential moving average,
\begin{equation}
    \lambda_i(t_n) = (1-\alpha)\,\lambda_i(t_n-1) + \alpha\,\hat{\lambda}_i(t_n),
    \label{eq:lra_ema}
\end{equation}
before entering the gradient descent update,
\begin{equation}
    \boldsymbol{\theta}_{t_n+1} = \boldsymbol{\theta}_t - \eta\,\nabla_{\boldsymbol{\theta}}\bigl(\mathcal{L}_\Omega(\boldsymbol{\theta}_{t_n}) + \sum_{i=1}^{M}\lambda_i(t_n)\,\mathcal{L}_i(\boldsymbol{\theta}_{t_n}\bigr).
\end{equation}

Despite its simplicity and demonstrated effectiveness, LRA exhibits several limitations. The weights in Equation \eqref{eq:lra_lambda_hat} are unbounded ratios, thus constraint terms with vanishing gradients may be up-scaled by several orders of magnitude. This may produce an effect analogous to an excessively large learning rate and a propensity to overshoot. Furthermore, by continually equalising gradient magnitudes irrespective of each term's optimisation progress, the scheme may incentivise the network to concentrate on the objectives that are easiest to improve at the expense of those lagging behind \cite{bischof_multi-objective_2025}. Finally, the per-term gradient statistics require a separate backward pass for each loss component, so the computational overhead grows linearly with the number of terms $M$.

\subsection{Neural Tangent Kernel}
\label{subsect:ntk}
Wang et al. \cite{wang_when_2022} provide a theoretical account of the training pathologies of PINNs through the lens of the Neural Tangent Kernel (NTK) \cite{jacot_neural_2018}, and derive an adaptive weighting scheme directly from the resulting convergence analysis. Considering the composite loss $\mathcal{L}(\boldsymbol{\theta})=\mathcal{L}_\Omega(\boldsymbol{\theta})+\mathcal{L}_\Gamma(\boldsymbol{\theta})$ minimised by gradient flow $\mathrm{d}\boldsymbol{\theta}/\mathrm{d}t_n=-\nabla_{\boldsymbol{\theta}}\mathcal{L}(\boldsymbol{\theta})$, the evolution of the network outputs on the boundary points $\boldsymbol{x}_\Gamma$ and the residual points $\boldsymbol{x}_\Omega$ obeys the linear system,
\begin{equation}
    \begin{bmatrix}
        \dfrac{\mathrm{d}u(\mathbf{x}_\Gamma;\boldsymbol{\theta}_{t_n}}{\mathrm{d}t} \\[6pt]
        \dfrac{\mathrm{d}\mathcal{N}[u](\mathbf{x}_\Omega;\boldsymbol{\theta}_{t_n})}{\mathrm{d}t_n}
    \end{bmatrix}
    = -
    \begin{bmatrix}
        \boldsymbol{K}_{uu}(t_n) & \boldsymbol{K}_{ur}(t_n) \\
        \boldsymbol{K}_{\Omega u}(t_n) & \boldsymbol{K}_{\Omega\Omega}(t_n)
    \end{bmatrix}
    \begin{bmatrix}
        u(\mathbf{x}_\Gamma;\boldsymbol{\theta}_{t_n}) - g(\mathbf{x}_\Gamma) \\
        \mathcal{N}[u](\mathbf{x}_\Omega;\boldsymbol{\theta}_{t_n}) - f(\mathbf{x}_\Omega)
    \end{bmatrix},
    \label{eq:ntk_dynamics}
\end{equation}
where the blocks of the NTK matrix $\boldsymbol{K}(t_n)$ are formed from inner products of parameter Jacobians, e.g. $\left(\boldsymbol{K}_{\Omega\Omega}\right)_{ij}(t_n) = \left\langle \mathrm{d}\mathcal{N}[u](\boldsymbol{x}_\Omega^i;\boldsymbol{\theta}_{t_n})/\mathrm{d}\boldsymbol{\theta},\; \mathrm{d}\mathcal{N}[u](\boldsymbol{x}_\Omega^j;\boldsymbol{\theta}_{t_n})/\mathrm{d}\boldsymbol{\theta} \right\rangle$. The authors prove that, for a one-hidden-layer network applied to a linear model problem, $\boldsymbol{K}(t_n)$ converges to a deterministic kernel that remains constant during training in the infinite-width limit, so that the training error decays approximately as $\exp(-\lambda_i t_n)$ along the $i$-th NTK eigendirection. Two pathologies follow, as the rapidly decaying eigenspectrum reproduces spectral bias \cite{rahaman_spectral_2019} within PINNs, and the eigenvalues of $\boldsymbol{K}_{\Omega\Omega}$ typically dominate those of $\boldsymbol{K}_{uu}$, causing the PDE residual to converge faster than the boundary terms. To equalise the average convergence rate $c = \operatorname{Tr}(\boldsymbol{K})/n$ across loss components, the weights are updated during training as,
\begin{equation}
    \lambda_\Gamma(t_n) = \frac{\operatorname{Tr}\bigl(\boldsymbol{K}(t_n)\bigr)}{\operatorname{Tr}\bigl(\boldsymbol{K}_{uu}(t_n)\bigr)},
    \qquad
    \lambda_\Omega(t_n) = \frac{\operatorname{Tr}\bigl(\boldsymbol{K}(t_n)\bigr)}{\operatorname{Tr}\bigl(\boldsymbol{K}_{\Omega\Omega}(t_n)\bigr)},
    \label{eq:ntk_weights}
\end{equation}
with the generalisation to $M$ loss terms obtained by replacing the denominator with the trace of the corresponding diagonal block. 
 
The principal appeal of the method is its theoretical grounding; the weights in Equation \eqref{eq:ntk_weights} follow directly from the eigenvalue analysis of the training dynamics in Equation \eqref{eq:ntk_dynamics}. However, the diagonal NTK blocks require the per-sample Jacobians $\boldsymbol{J}_u$ and $\boldsymbol{J}_\Omega$, whose cost scales with both the batch size and the parameter count. Furthermore, the kernel's constancy has only been proven for single-hidden-layer networks, linear PDEs, and infinitesimal learning rates; for (more commonly used) deep architectures, nonlinear operators, and adaptive optimisers, the kernel may drift during training \cite{wang_when_2022}. Finally, the authors note that trace-based reweighting cannot not resolve any spectral bias as the NTK eigenspectrum is rescaled but not reshaped.

\subsection{Residual-based Resampling}
\label{subsect:rar}
Rather than modifying the loss weights directly, residual-based adaptive sampling schemes \cite{wu_comprehensive_2023, lu_deepxde_2021} redistribute the collocation points themselves, concentrating the PDE loss where the network is performing worst. Wu et al. \cite{wu_comprehensive_2023} present a unifying study of this family of methods, generalising the original residual-based adaptive refinement of Lu et al. \cite{lu_deepxde_2021} and the importance-sampling scheme of Nabian et al. \cite{nabian_efficient_2021}. Given the point-wise PDE residual $\varepsilon(\mathbf{x}) = \left| \mathcal{F}\!\left(\mathbf{u}_{\boldsymbol{\theta}} , \partial_{t}\mathbf{u}_{\boldsymbol{\theta}} , \partial_{\mathbf{x}}\mathbf{u}_{\boldsymbol{\theta}} , \dots\ ; \boldsymbol{\mu}\right) \right|$, their residual-based adaptive distribution method periodically resamples the entire collocation set $\hat\Omega$ from the probability density,
\begin{equation}
    p(\mathbf{x}) \;\propto\; \frac{\varepsilon^{q}(\mathbf{x})}{\mathbb{E}\left[\varepsilon^{q}(\mathbf{x})\right]} + c,
    \label{eq:rad_pdf}
\end{equation}
where $q \geq 0$ sharpens the concentration around high-residual regions and $c \geq 0$ blends in a uniform floor that preserves global coverage. The limits $q=0$ and $q \to \infty$ recover uniform resampling and greedy refinement respectively. The variant employed in this work is the greedy refinement scheme; in Wu et al. \cite{wu_comprehensive_2023} it is termed ``RAD-G'', but here we refer to it as ``RAR'' to follow the naming convention of Hao et al. \cite{hao_pinnacle_2024}. Training is partitioned into segments of fixed length, and after each segment the residuals are evaluated over the current collocation set, with the $m$ points of the largest residual appended to $\hat\Omega$ as additional anchors before training resumes. As the candidate pool is the existing training set, selected points are effectively duplicated. Thus, a high-residual location $\mathbf{x}_j$ appears multiple times in the Monte Carlo estimate of the PDE loss and its per-point contribution is multiplied.
 
This observation reflects a deeper equivalence noted in Wu et al. \cite{wu_comprehensive_2023}, that adaptive sampling is point-wise loss reweighting in disguise. For a large number of collocation points, the PDE loss in Equation \eqref{eq:scalarisation} approximates the expectation $\mathbb{E}_{\mathcal{U}}\!\left[\varepsilon^{2}(\mathbf{x})\right]$ under the uniform distribution $\mathcal{U}(\Omega)$, whereas sampling from the density in Equation \eqref{eq:rad_pdf} instead minimises,
\begin{equation}
    \mathcal{L}_\Omega \;\approx\; \mathbb{E}_{p}\!\left[\varepsilon^{2}(\mathbf{x})\right]
    \;=\; \mathbb{E}_{\mathcal{U}}\!\left[\, w(\mathbf{x})\,\varepsilon^{2}(\mathbf{x})\right],
    \qquad w(\mathbf{x}) \propto p(\mathbf{x}),
    \label{eq:rar_reweighting}
\end{equation}
i.e., a residual-weighted objective in which the implicit weight $w(\mathbf{x})$ is itself a monotone function of the residual. Therefore, adaptive sampling can be viewed as a spatially-resolved analogue of loss-balancing schemes, which acts within the PDE term rather than between loss terms. However, the refinement is purely greedy, as anchors are never removed once they have been added; thus, the point set grows monotonically and early, possibly transient, residual spikes permanently bias the sampling distribution. The implicit weighting in Equation \eqref{eq:rar_reweighting} is also self-referential, which can over-emphasise irreducible residuals (e.g., near singularities or under-resolved features) at the expense of global accuracy. This is a failure mode that the uniform floor $c$ in Equation \eqref{eq:rad_pdf} only partially mitigates. Finally, during each refinement step the residual operator is evaluated through additional forward and automatic-differentiation passes. This overhead grows with problem dimension and with the density of collocation points required to locate residual peaks \cite{wu_comprehensive_2023}.

\subsection{Relative Loss Balancing with Random Lookback}
\label{subsect:relobralo}
ReLoBRaLo \cite{bischof_multi-objective_2025} synthesises attributes of several other loss balancing schemes: like SoftAdapt \cite{heydari_softadapt_2019}, it operates exclusively on loss statistics rather than gradient statistics; like GradNorm \cite{chen_gradnorm_2018}, it measures the relative training progress of each term as a ratio of losses across iterations; and like LRA \cite{wang_understanding_2021}, it smooths the resulting weights via exponential decay. An instantaneous set of scaling factors is obtained by passing the relative progress of each of the $m$ loss terms between iterations $t_n'$ and $t_n$ through a temperature-controlled softmax,
\begin{equation}
    \lambda_i^{\mathrm{bal}}(t_n, t_n') =
    m \cdot \frac{\exp\!\left(\dfrac{\mathcal{L}_i(t_n)}{\tau\,\mathcal{L}_i(t_n')}\right)}
    {\sum_{j=1}^{m}\exp\!\left(\dfrac{\mathcal{L}_j(t_n)}{\tau\,\mathcal{L}_j(t_n')}\right)},
    \qquad i = 1, \dots, m,
    \label{eq:relobralo_bal}
\end{equation}
where the temperature $\tau$ modulates the aggressiveness of the balancing. $\tau \rightarrow \infty$ leads to uniform weighting, while $\tau \rightarrow 0$ approaches an argmax that assigns all weight to the slowest-progressing term. The distinguishing feature of the method is its stochastic ``random lookback''. A Bernoulli random variable $\rho$ (the saudade parameter, chosen so that $\mathbb{E}[\rho]$ is close to 1) decides at each step whether to carry forward the scalings of the previous iteration or to re-anchor them to the relative progress made since the start of training,
\begin{equation}
    \lambda_i^{\mathrm{hist}}(t_n) = \rho\,\lambda_i(t_n-1) + (1-\rho)\,\lambda_i^{\mathrm{bal}}(t_n, 0),
    \label{eq:relobralo_hist}
\end{equation}
after which the applied weights follow from an exponential moving average with decay rate $\alpha$,
\begin{equation}
    \lambda_i(t_n) = \alpha\,\lambda_i^{\mathrm{hist}}(t_n) + (1-\alpha)\,\lambda_i^{\mathrm{bal}}(t_n, t_n-1).
    \label{eq:relobralo_ema}
\end{equation}
The occasional lookback provides episodic impulses that can perturb the loss landscape and help the optimiser escape local minima, while permitting a lower $\alpha$ (and hence faster adaptation) than would otherwise be safe \cite{bischof_multi-objective_2025}.
 
ReLoBRaLo offers two key advantages over gradient-statistics-based schemes. Firstly, the unbounded up-scaling pathology of LRA is avoided via the softmax normalisation bounds the sum of the scalings, and the weighting weakly encourages each update to Pareto-dominate its predecessor. Secondly, it requires only a single backward pass per iteration. However, the scheme has its limitations. Balancing weights purely on loss statistics implicitly assumes that gradient magnitudes track loss magnitudes, which only holds true when all objectives share a common loss functional \cite{heydari_softadapt_2019, bischof_multi-objective_2025}. Furthermore, the method introduces three coupled hyperparameters ($\alpha$, $\tau$, $\rho$) whose optima are problem-dependent, which partially reintroduces the tuning burden that adaptive balancing is intended to remove. Finally, high values of $\alpha$ (which are necessary for ``remembering'' term deteriorations over longer horizons) induce a latency between the growth of a term's loss and the corresponding reaction of its scaling, and the stochasticity injected by the random lookback renders the weight trajectories noisier and less interpretable as a training diagnostic \cite{bischof_multi-objective_2025}.

\subsection{Statistical methodology}
\label{subsect:stat_meth}
For fair comparison across different PDEs (which naturally have different scales), we use the $\ell_2$ relative error ($\ell_2$RE),
\begin{equation}
    \ell_2\mathrm{RE} = \sqrt{\frac{\sum_{i=1}^{n}(y_i-y_i^{\prime})^2}{\sum_{i=1}^{n}y_i^{\prime 2}}}, 
\end{equation}
where $y_i$  denotes the network prediction and $y_i^{\prime}$ is the reference solution at the $i$-th evaluation point. 

Methods were compared across the PINNacle benchmark suite following the protocol of Demšar \cite{demsar_statistical_2006} for the comparison of learning algorithms over multiple datasets. For each benchmark problem, the $k=6$ methods were assigned fractional ranks of their mean $\ell_2$RE over five repeated runs (where the lowest error is given the rank of 1, with exactly equal values sharing the average of the tied positions), and ranks were averaged across problems. A global difference among methods was assessed with the Friedman test \cite{friedman_use_1937, friedman_comparison_1940} together with the less conservative Iman-Davenport correction \cite{iman_approximations_1980}, computed over the $N$ benchmarks for which all methods returned valid results. Average ranks were compared with the Nemenyi post-hoc test \cite{nemenyi_distribution-free_1963}, under which two methods are considered significantly different if their average ranks are separated by at least the critical difference $\mathrm{CD} = q_{\alpha}\sqrt{k(k+1)/(6N)}$. These comparisons are visualised with critical-difference diagrams \cite{demsar_statistical_2006}.

We applied the pairwise procedure recommended by Demšar \cite{demsar_statistical_2006}, since rank-based tests discard the magnitudes of the per-problem differences. We also performed a two-sided Wilcoxon signed-rank test \cite{wilcoxon_individual_1945} on the per-problem differences of $\log$-transformed errors between GSPW and each baseline under consideration, which is equivalent to testing whether the median per-problem error ratio differs from unity. The resulting $p$-values were adjusted (for the five comparisons) with Holm's step-down procedure \cite{holm_simple_1979}, and the geometric mean of the per-problem error ratios (i.e., GSPW/baseline) is reported as the effect size (with values below one favouring GSPW). For all tests we set statistical significance at $\alpha = 0.05$.

\section{Results}
\label{sect:results}
\begin{figure}[pos=h]
	\centering
	\includegraphics[width=.9\textwidth]{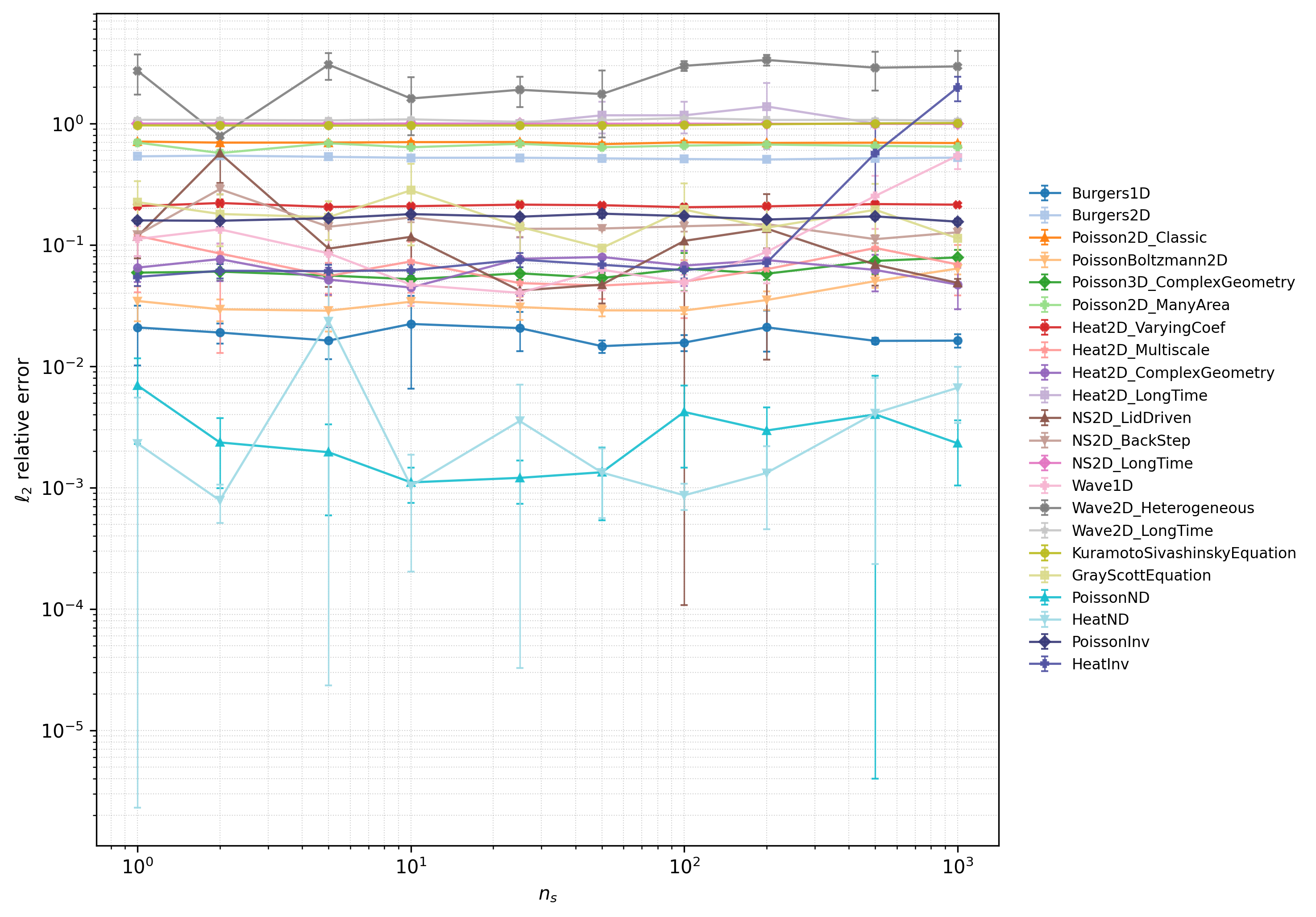}
	\caption{Scaling of $\ell_2$RE error with varying $n_s$. The mean of 5 runs are displayed, with the standard deviation as error bars. No distinct trend emerges across all PDEs.}
	\label{FIG:l2rel_vs_ns}
\end{figure}

\begin{figure}[pos=h]
	\centering
	\includegraphics[width=.9\textwidth]{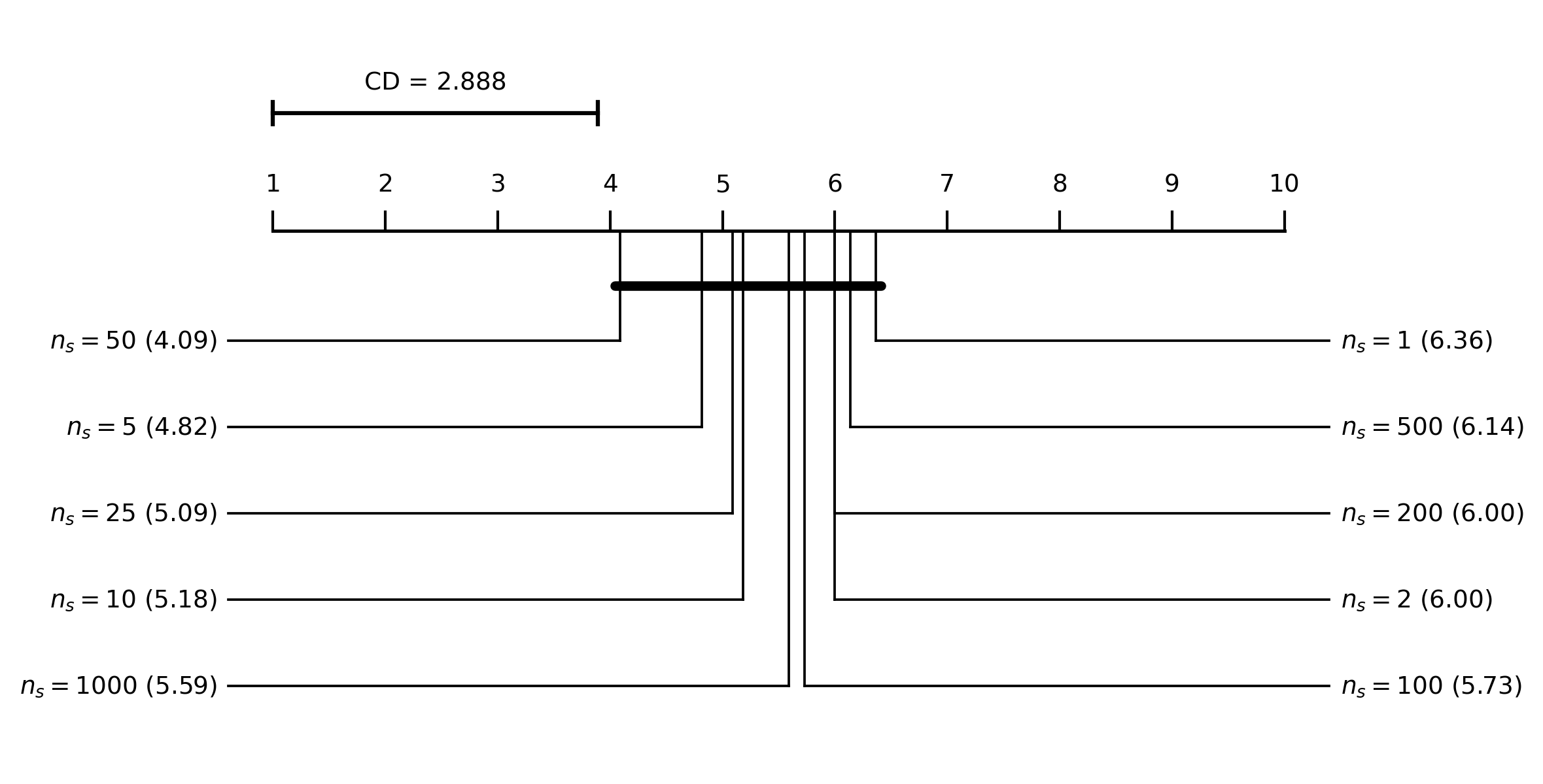}
	\caption{Critical differences diagram for $\ell_2$RE for varying $n_s$, with $N=22$ and $\alpha=0.05$. Although the difference is not statistically significant, $n_s=50$ had the lowest average rank.}
	\label{FIG:l2rel_cd_ns}
\end{figure}

\begin{figure}[pos=h]
	\centering
	\includegraphics[width=.9\textwidth]{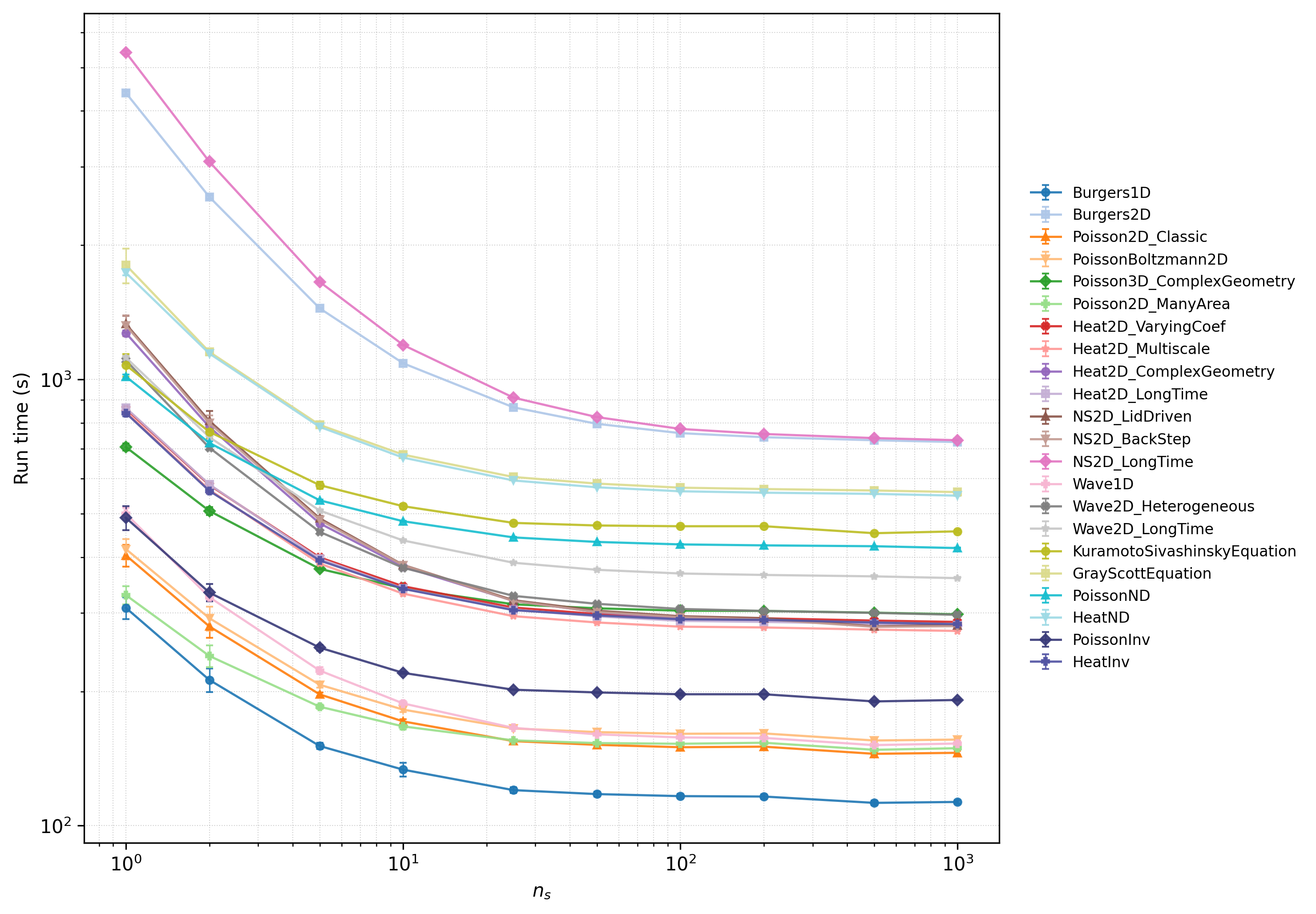}
	\caption{Scaling of training time with varying $n_s$. The mean of 5 runs are displayed, with the standard deviation as error bars. Training time steadily decreases with increasing $n_s$ due to reduced backward passes; however, beyond $n_s=50$, training time reductions are minimal.}
	\label{FIG:run_time_ns_ns}
\end{figure}

The full details of the PINNacle benchmark PDEs can be found in Hao et al. \cite{hao_pinnacle_2024}. For fair comparison against other methods, we use the same default network as Hao et al. \cite{hao_pinnacle_2024}, comprising a 5 layer fully-connected neural network, with 100 neurons per layer. Every method, for every PDE, was trained for 20,000 iterations with a learning rate of $10^{-3}$. Each experiment was run 5 times, with each run allocated one NVIDIA\textregistered H100 GPU and 6 Intel\textregistered Xeon\textregistered Platinum 8468 cores with 16GB of host memory on a shared high-performance computing cluster. A full list of hyperparameters used can be found in Appendix \ref{app:hyperparams}. We use consistent hyperparameters across all experiments to test out-of-the-box utility without resorting to hyperparameter optimisation, as computationally expensive tuning is one of the major problems adaptive balancing methods are supposed to remove. All Adam, LRA, and RAR hyperparameters are inherited from Hao et al.'s \cite{hao_pinnacle_2024} defaults, while the NTK method does not require additional hyperparameters. Our default hyperparameters for ReLoBRaLo are based on the most common top performing hyperparameters in Bischof and Kraus's \cite{bischof_multi-objective_2025}'s experiments on the PINNacle dataset. The GSPW hyperparameters (see Appendix \ref{app:hyperparams}) were fixed a priori through qualitative reasoning about each parameter's role: the EMA decay rates ($\beta_n$, $\beta_g$, and $\beta_c$) were set in a conventional range for online gradient statistics; the floors ($\epsilon_r$ and $w_{\min}$) and ceiling ($w_{\max}$) were chosen to bound the weights within a broad but numerically safe range; and $\epsilon$ is a standard numerical stabiliser. However, for insights into the trade-off between training time and performance (with fixed network size), we perform a sweep of $n_s$, with all other hyperparameters held constant. Figure \ref{FIG:l2rel_vs_ns} shows that there was no clear trend in performance across all PDEs with $n_s = [1,2,5,10,25,50,100,200,500,1000]$. The Friedman test did not indicate a significant global difference (see Figure \ref{FIG:l2rel_cd_ns}) across $n_s$; however, $n_s=50$ had the lowest average rank. This finding, combined with the observed plateau in training time with $n_s=50$ (see Figure \ref{FIG:run_time_ns_ns}), led us to choose $n_s=50$ for further experiments comparing GSPW to the other methods. 

\FloatBarrier

\begin{figure}[pos=h]
	\centering
	\includegraphics[width=.9\textwidth]{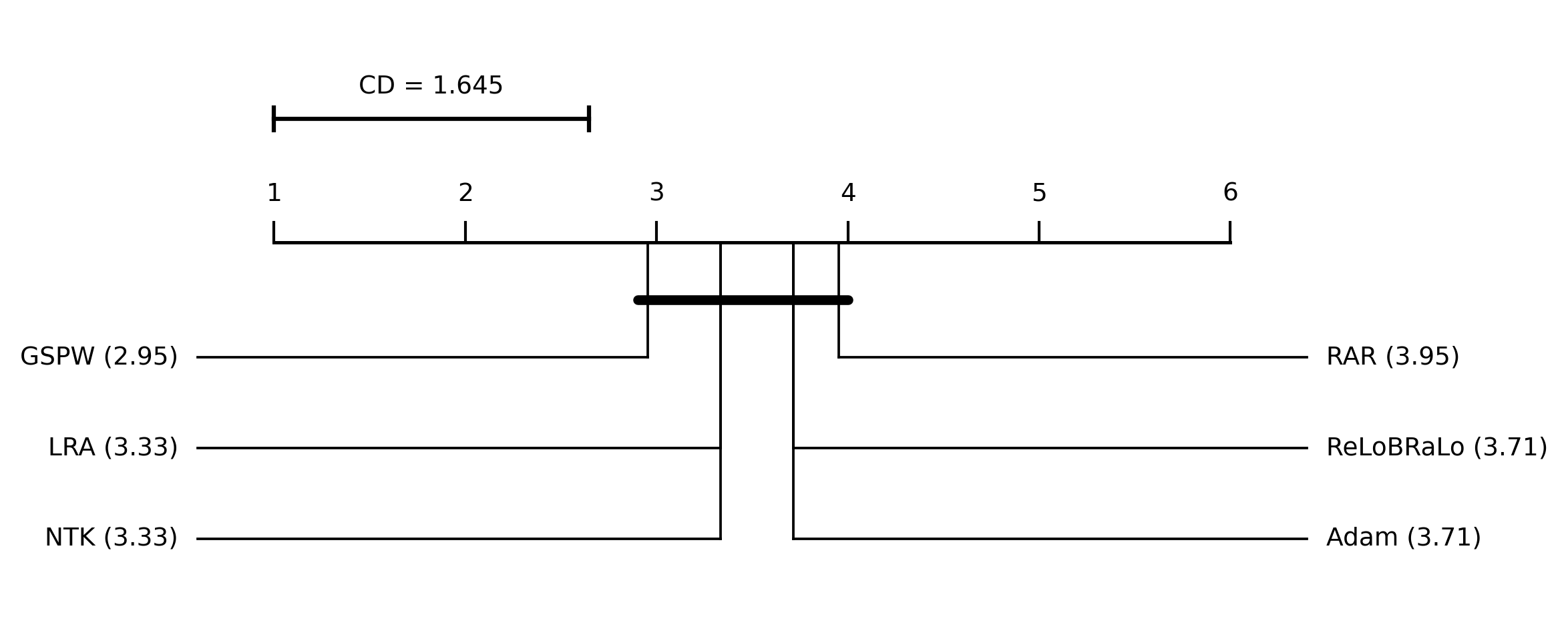}
	\caption{Nemenyi critical differences diagram for $\ell_2$RE across the different methods, with $N=21$ and $\alpha=0.05$. GSPW had the lowest average rank, but the difference is not statistically significant.}
	\label{FIG:l2rel_cd}
\end{figure}

Results for the $\ell_2$RE can be found in Table \ref{tab:pinnacle_results} and Figure \ref{FIG:l2rel_cd} shows the critical differences diagram. GSPW acheived the best average rank ($2.95$, compared to $3.33$-$3.95$ for the other methods over the $N=21$ complete benchmarks), the lowest mean $\ell_2$RE ($0.400$, compared to $0.404$-$0.622$), and the most first-place finishes ($6$ of $22$ problems, compared with no more than $4$ for any other method). It was also the only weighting scheme among the top-two performers to complete all $22$ problems; the reported omnibus and rank statistics exclude the Navier-Stokes Lid Driven problem, as LRA failed to produce a valid solution (hence, LRA's mean error is computed over $21$ problems). However, the Friedman test did not indicate a significant global difference among the six methods across the entire suite ($\chi^2(5) = 3.91$, $p = 0.56$; Iman-Davenport $F(5,100) = 0.77$, $p = 0.57$). Furthermore, the spread of average ranks ($1.00$ between the best and worst method) is below the Nemenyi critical difference ($\mathrm{CD} = 1.645$ for $k=6$, $N=21$), so no pair of methods can be separated on the basis of ranks alone. Thus, the PINNacle suite is underpowered to resolve these differences.

\begin{table}[width=.9\linewidth,cols=4,pos=h]
\caption{Comparison of $\ell_2$RE against the reference solution on the PINNacle benchmark. The mean of five runs is reported for each loss balancing scheme for each benchmark PDE, and the reported average $\ell_2$RE is the mean of the 22 experiments. For readability, the standard deviations are omitted and can be found in Appendix \ref{app:results}. Best results are in \textbf{bold}, and we do not bold any results for a given PDE if the $\ell_2$RE of all methods is $>0.95$. NaN means the method does not converge and if a loss balancing scheme did not converge for all experiments, then its average is taken only from successful runs and is denoted with an asterisk ``$^*$''. }\label{tab:pinnacle_results}
\begin{tabular*}{\tblwidth}{@{} LLLLLLL@{} }
\toprule
PDE & Adam & LRA & NTK & RAR & ReLoBRaLo & GSPW \\
\midrule
Burgers 1D & 1.96e-2 & 8.24e-2 & 2.04e-2 & 3.72e-2 & 1.16e-1 & \textbf{1.46e-2} \\
Burgers 2D & 5.10e-1 & 4.66e-1 & \textbf{4.60e-1} & 5.09e-1 & 5.57e-1 & 5.16e-1 \\
Poisson 2D Classic & 7.12e-1 & 2.68e-2 & \textbf{1.69e-2} & 7.05e-1 & 6.62e-1 & 6.76e-1 \\
Poisson-Boltzmann 2D & 6.10e-1 & 4.12e-2 & \textbf{1.36e-2} & 6.19e-1 & 6.26e-1 & 2.89e-2 \\
Poisson 3D Complex Geometry & 5.23e-1 & 1.09e-1 & 9.47e-1 & 5.52e-1 & 5.60e-1 & \textbf{5.34e-2} \\
Poisson 2D Many Area & 6.40e-1 & 7.57e-1 & 7.42e-1 & 6.50e-1 & \textbf{5.70e-1} & 6.38e-1 \\
Heat 2D Varying Coefficients & 9.44e-1 & 2.11e-1 & \textbf{2.08e-1} & 9.65e-1 & 8.03e-1 & 2.12e-1 \\
Heat 2D Multi-Scale & 6.30e-2 & 5.38e-2 & 6.77e-2 & 8.65e-2 & \textbf{4.43e-2} & 4.63e-2 \\
Heat 2D Complex Geometry & 2.65e-2 & 1.26e-1 & 1.03e-1 & \textbf{2.62e-2} & 4.27e-2 & 7.95e-2 \\
Heat 2D Long Time & 9.99e-1 & 9.99e-1 & 9.99e-1 & 9.99e-1 & 9.99e-1 & 1.17e0 \\
Navier-Stokes Lid-Driven & 6.00e-2 & NaN & 2.55e-1 & 5.63e-2 & 1.21e0 & \textbf{4.71e-2} \\
Navier-Stokes Back Step & 1.30e-1 & 3.51e-1 & 3.00e-1 & \textbf{1.23e-1} & 2.14e-1 & 1.36e-1 \\
Navier-Stokes Long Time & 9.95e-1 & 9.99e-1 & 9.98e-1 & 9.95e-1 & 1.00e0 & 9.97e-1 \\
Wave 1D & 5.80e-1 & 3.68e-1 & 1.18e-1 & 5.63e-1 & 9.09e-1 & \textbf{6.24e-2} \\
Wave 2D Heterogeneous & 1.65e0 & 1.56e0 & 1.52e0 & 1.26e0 & 1.56e0 & 1.75e0 \\
Wave 2D Long Time & 1.41e0 & 1.03e0 & 1.02e0 & 1.54e0 & 1.02e0 & 1.07e0 \\
Kuramoto Sivashinsky & 1.01e0 & 9.60e-1 & 9.62e-1 & 1.01e0 & 9.78e-1 & 9.63e-1 \\
Gray Scott & 9.55e-2 & 1.14e-1 & 3.51e-1 & 1.43e-1 & 2.07e-1 & \textbf{9.44e-2} \\
Poisson N-Dimensional & 3.46e-3 & \textbf{1.88e-4} & 1.02e-3 & 3.55e-3 & 1.46e-3 & 1.34e-3 \\
Heat N-Dimensional & 6.20e-3 & 1.56e-3 & 4.31e-3 & 4.60e-3 & 1.44e-3 & \textbf{1.33e-3} \\
Poisson Inverse & \textbf{8.40e-2} & 1.72e-1 & 1.93e-1 & 9.32e-2 & 9.24e-2 & 1.81e-1 \\
Heat Inverse & 1.68e0 & \textbf{5.34e-2} & 9.78e-2 & 1.57e0 & 1.52e0 & 6.86e-2 \\
\midrule
Average & 5.80e-1 & 4.04e-1$^*$ & 4.27e-1 & 5.68e-1 & 6.22e-1 & \textbf{4.00e-1} \\
\bottomrule
\end{tabular*}
\end{table}

\FloatBarrier

\begin{figure}[pos=h]
	\centering
	\includegraphics[width=.9\textwidth]{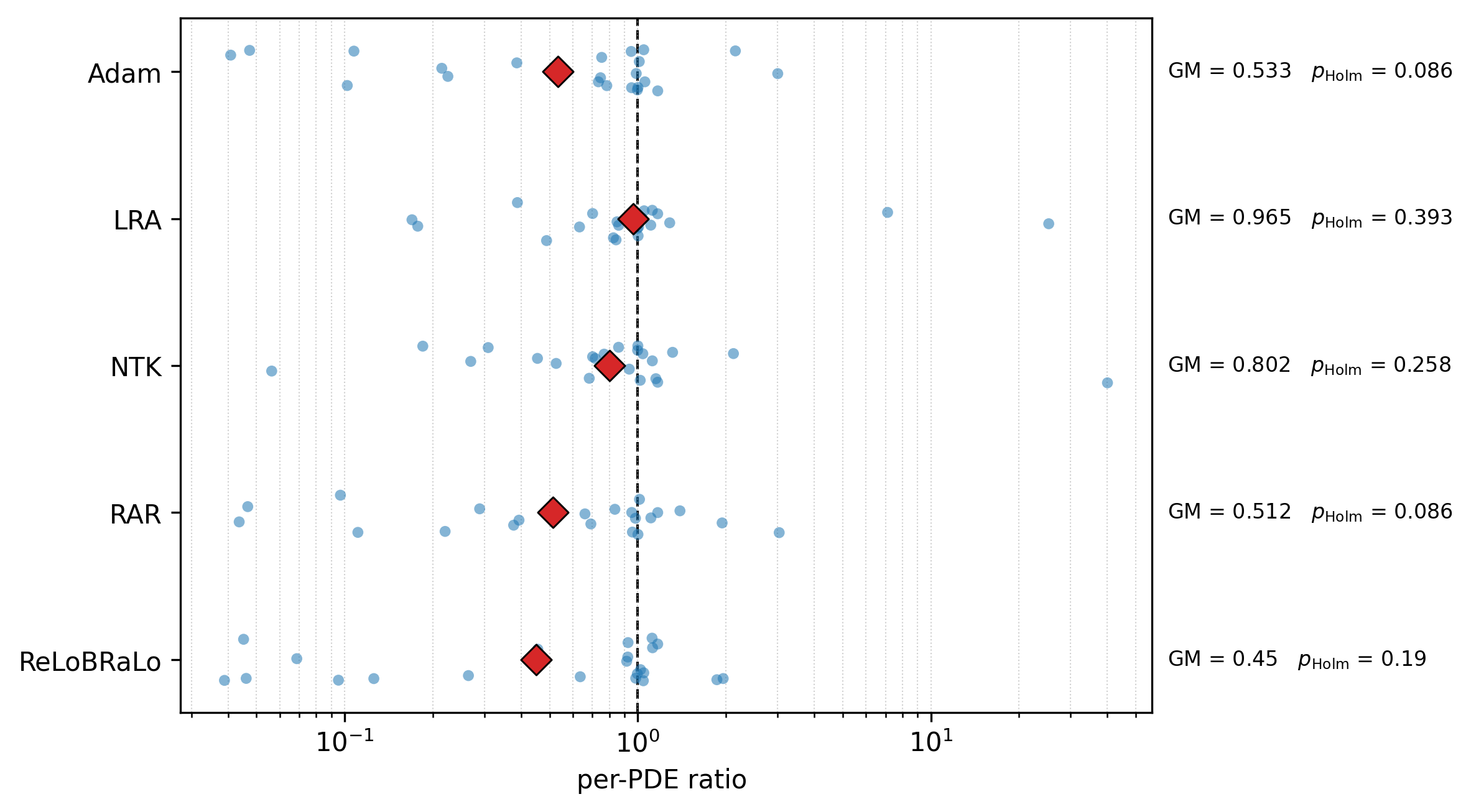}
	\caption{Two-sided Wilcoxon signed-rank test of $\ell_2$RE for the different methods versus GSPW. Although the differences are not statistically significant ($p_{\mathrm{Holm}}\geq 0.05$), the geometric mean (GM) is below 1 for all methods.}
	\label{FIG:l2rel_wilcoxon}
\end{figure}

The pairwise Wilcoxon analysis (see Figure \ref{FIG:l2rel_wilcoxon}) presents a consistent directional picture. The geometric-mean error ratio of GSPW was $< 1$ against all five baselines, with $0.53$ versus Adam, $0.51$ versus RAR, $0.45$ versus ReLoBRaLo, $0.80$ versus NTK, and $0.97$ versus LRA. This indicates that GSPW roughly halved the error of the Adam baseline and of the RAR and ReLoBRaLo schemes. The comparisons against Adam and RAR were nominally significant ($p = 0.021$ and $p = 0.017$, respectively), but were no longer significant after the Holm correction (both adjusted $p = 0.086$). All remaining comparisons were not statistically significant (with adjusted $p \geq 0.19$).

Taken together, the analysis does not support a claim of uniform superiority for any method, including GSPW, at $\alpha = 0.05$. Instead, it indicates that GSPW's advantage is problem-dependent. Its gains are concentrated on a subset of benchmarks, including reductions of roughly an order of magnitude relative to the Adam baseline on the 1D Wave problem, 2D Poisson-Boltzman problem, 3D Poisson problem with Complex Geometry, and Inverse Heat problem. Meanwhile its performance is comparable to the strongest baseline on most of the remaining problems. The only problems in which GSPW had the worst $\ell_2$RE were the Long Time 2D Heat problem and Heterogeneous 2D Wave problem; however, all methods performed poorly (i.e., errors greater than 99\%) on these problems, suggesting that these are inherently difficult problems for PINNs. The favourable direction of the effect sizes, the best average rank, and the absence of failed runs characterise GSPW as at least competitive with the established weighting schemes. However, these gains' heterogeneity across problems prevents a statistically significant global separation on this benchmark suite. For comprehensive analysis, full results for the mean square error (MSE), maximum error (mERR), and Fourier RMSE (fRMSE) can also be found in Appendix \ref{app:results}; all metrics support GSPW's competitiveness, yet none show global statistical significance between methods. 

The failure of LRA to converge on the Navier-Stokes Lid Driven problem was also observed by Hao et al. \cite{hao_pinnacle_2024} and Bischof and Kraus \cite{bischof_multi-objective_2025}. As discussed in Section \ref{subsect:lra}, this is likely due to a training instability stemming from the unbounded ratios in Equation \eqref{eq:lra_lambda_hat}. ReLoBRaLo's failure to outperform the uniform-weighting Adam baseline average when fixed hyperparameters are used contradicts the results \cite{bischof_multi-objective_2025} found when hyperparameter tuning was used for each individual PDE. This highlights ReLoBRaLo's reliance on computationally expensive tuning, which defeats some of the purpose of adaptive balancing schemes. Although NTK was close to GSPW in average performance, it required roughly double the computational time (see Section \ref{subsect:time}). However, it is crucial to note that no method was able to outperform the Adam baseline on all PDEs. This highlights the challenges in designing loss balancing schemes with versatile out-of-the-box performance. As these are exactly the conditions required for wide-spread real-world adoption, these results suggest that future work should rely less on computationally expensive optimisation for specific PDEs, and focus more on general applicability. 
\FloatBarrier

\subsection{Training time}
\label{subsect:time}
Table \ref{tab:pinnacle_time} shows that the training time for GSPW (with $n_s=50$) incurred an average $\sim$14\% wall-clock overhead compared to the base Adam method for a fully-connected neural network with 5 layers, each with a width of 100 neurons (as per the PINNacle default \cite{hao_pinnacle_2024}). The two methods of closest comparable accuracy, LRA and NTK, incurred $\sim$276\% and $\sim$161\% average wall-clock overhead respectively, highlighting GSPW's relative computational efficiency. For some PDEs the mean run-time for RAR was less than that of the baseline vanilla PINN. The RAR method should always have computation overhead on top of the uniform-weighted vanilla-PINN (due to the resampling), and thus these minor reductions in run-time are due to these experiments being run on a distributed high-performance computing cluster, where other processes running on the same compute node can influence compute time due to changes in global IO load.

\begin{table}[width=.9\linewidth,cols=4,pos=h]
\caption{Comparison of run-time for each of the loss-balancing methods on the PINNacle benchmark divided by the run-time of the uniform-weighted Adam baseline method. The mean of five runs is reported for each loss balancing scheme for each benchmark PDE, and the reported average run-time ratio is the mean of the 22 experiments. For readability, the standard deviations are omitted and can be found in Appendix \ref{app:results}. ``-'' denotes an experiment which did not converge. If a loss balancing scheme did not converge for all experiments, then its average is taken only from successful runs and is denoted with an asterisk ``$^*$''. }\label{tab:pinnacle_time}
\begin{tabular*}{\tblwidth}{@{} LLLLLL@{} }
\toprule
PDE & LRA & NTK & RAR & ReLoBRaLo & GSPW\\
\midrule
Burgers 1D & 2.71 & 2.40 & 0.996 & 1.13 & 1.33 \\
Burgers 2D & 6.03 & 2.67 & 1.00 & 1.01 & 1.12 \\
Poisson 2D Classic & 2.74 & 2.45 & 0.999 & 1.11 & 1.32 \\
Poisson-Boltzmann 2D & 2.74 & 2.47 & 1.00 & 1.11 & 1.32 \\
Poisson 3D Complex Geometry & 2.42 & 2.63 & 1.00 & 1.03 & 1.07 \\
Poisson 2D Many Area & 2.17 & 2.46 & 1.00 & 1.11 & 1.30 \\
Heat 2D Varying Coefficients & 3.09 & 2.64 & 1.00 & 1.03 & 1.08 \\
Heat 2D Multi-Scale & 3.14 & 2.64 & 1.00 & 1.03 & 1.08 \\
Heat 2D Complex Geometry & 4.56 & 2.62 & 1.00 & 1.03 & 1.11 \\
Heat 2D Long Time & 3.13 & 2.63 & 1.00 & 1.03 & 1.09 \\
Navier-Stokes Lid-Driven & - & 2.54 & 1.00 & 1.07 & 1.36 \\
Navier-Stokes Back Step & 4.60 & 2.54 & 1.00 & 1.07 & 1.35 \\
Navier-Stokes Long Time & 7.41 & 2.65 & 1.00 & 1.01 & 1.15 \\
Wave 1D & 3.31 & 2.45 & 1.00 & 1.11 & 1.34 \\
Wave 2D Heterogeneous & 3.76 & 2.65 & 1.00 & 1.03 & 1.11 \\
Wave 2D Long Time & 3.14 & 2.66 & 1.00 & 1.03 & 1.07 \\
Kuramoto Sivashinsky & 2.25 & 2.59 & 0.997 & 1.04 & 1.28 \\
Gray Scott & 3.10 & 2.53 & 1.00 & 1.02 & 1.06 \\
Poisson N-Dimensional & 2.43 & 2.67 & 1.00 & 1.02 & 1.06 \\
Heat N-Dimensional & 3.15 & 2.69 & 1.00 & 1.02 & 1.06 \\
Poisson Inverse & 2.74 & 2.50 & 0.998 & 1.08 & 1.31 \\
Heat Inverse & 3.12 & 2.60 & 1.00 & 1.03 & 1.09 \\
\midrule
Average & 3.76$^*$ & 2.61 & 1.00 & 1.03 & 1.14 \\
\bottomrule
\end{tabular*}
\end{table}
\FloatBarrier

\subsection{Ablations}
\label{subsect:Ablation}
\begin{figure}[pos=h]
	\centering
	\includegraphics[width=.9\textwidth]{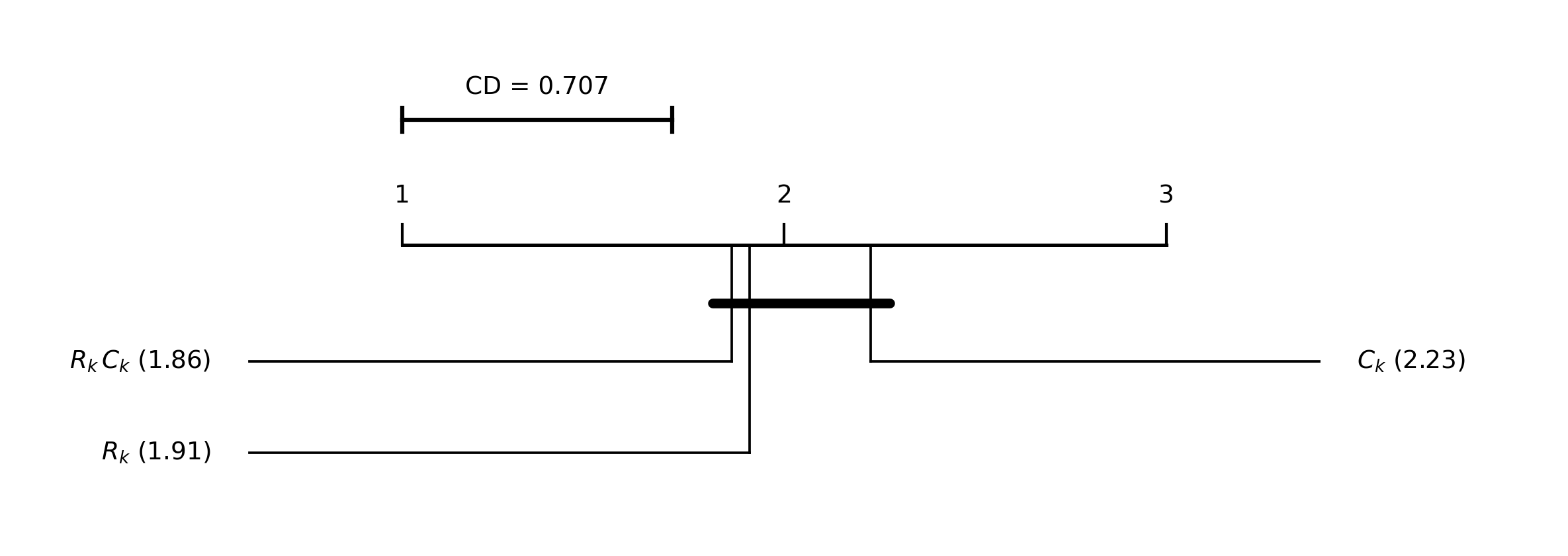}
	\caption{Nemenyi critical differences diagram for $\ell_2$RE across the ablations, with $N=22$ and $\alpha=0.05$. Although the difference is not statistically significant, $R_k$ appears to drive GSPW's performance.}
	\label{FIG:l2rel_cd_ablate}
\end{figure}

\begin{figure}[pos=h]
	\centering
	\includegraphics[width=.9\textwidth]{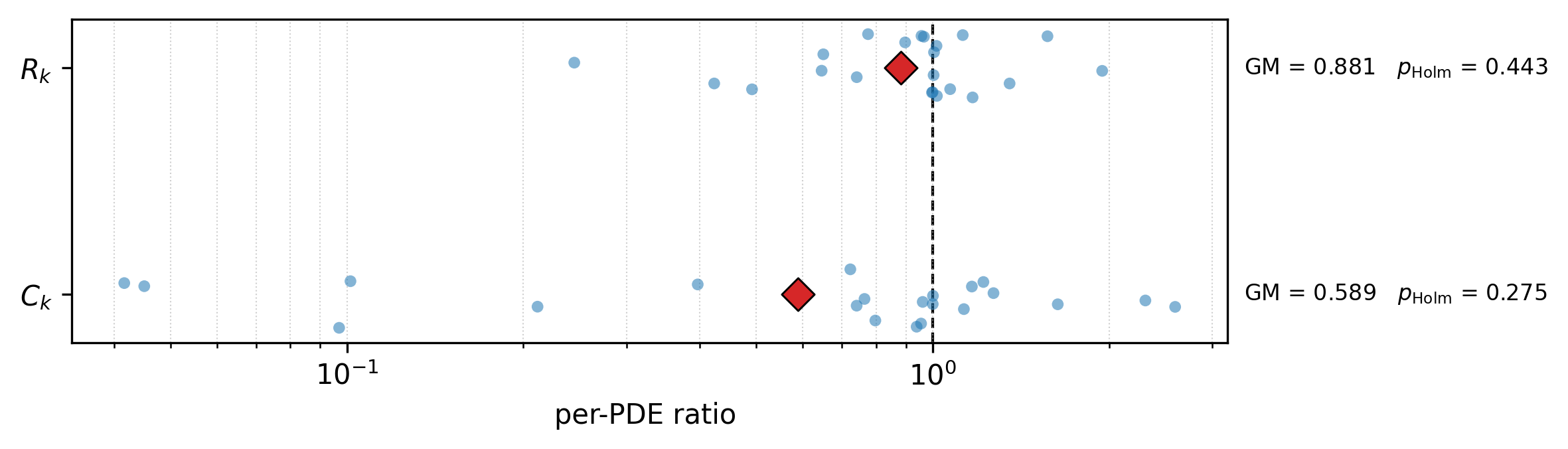}
	\caption{Two-sided Wilcoxon-signed rank test of $\ell_2$RE for $R_k$-only and $C_k$-only versus full GSPW. Although the differences are not statistically significant ($p_{\mathrm{Holm}}\geq 0.05$), the geometric mean (GM) is below 1 for both ablations (suggesting the two components work complementarily), with $R_k$ appearing to be the main factor for GSPW's performance.}
	\label{FIG:l2rel_wilcoxon_ablate}
\end{figure}

To isolate the contribution of the two weighting signals, we compared the full method ($R_k C_k$) against two single-signal ablations retaining only the norm-ratio term ($R_k$) or only the consistency term ($C_k$), over all $N=22$ benchmark problems. Neither ablation was statistically separable from the full method in $\ell_2$RE, as the Friedman test found no global difference ($\chi^2(2) = 1.73$, $p = 0.42$; Iman--Davenport $F(2,42) = 0.86$, $p = 0.43$; average ranks $1.86$, $1.91$, and $2.23$ for $R_k C_k$, $R_k$, and $C_k$, respectively, against a Nemenyi critical difference of $0.71$ - see Figure \ref{FIG:l2rel_cd_ablate}) and the Wilcoxon signed-rank tests were likewise non-significant (geometric-mean error ratios of $0.88$ versus $R_k$, Holm-adjusted $p = 0.44$, and $0.59$ versus $C_k$, Holm-adjusted $p = 0.27$ - see Figure \ref{FIG:l2rel_wilcoxon_ablate}). 

The effect sizes show a clear asymmetry between the two signals. Removing $R_k$ is costly, as the $C_k$-only variant degrades severely on precisely the problems where the full method achieves its largest gains, with $\ell_2$RE increasing by roughly an order of magnitude or more on the Inverse Heat problem ($1.65$ against $0.069$), 2D Poisson-Boltzmann problem ($0.64$ against $0.029$), and 3D Poisson problem with complex geometry ($0.55$ against $0.053$), and its mean error rises to $0.575$ against $0.400$ for the full method. Removing $C_k$ is largely benign; the $R_k$-only variant achieves a marginally lower arithmetic-mean error ($0.379$), which is driven by a small advantage on the hardest wave-propagation problems (primarily the 2D Heterogeneous Wave problem, in which all tested methods and ablation have $\ell_2\mathrm{RE}\geq1$). However, the full method retains the better average rank and improves on the ablated version by factors of two to four on individual problems such as the N-Dimensional Heat problem, Multiscale 2D Heat problem, and the Lid-Driven 2D Navier-Stokes problem. Therefore, we propose that the norm-ratio term $R_k$ is the primary driver of the method's accuracy, while the consistency term $C_k$ contributes problem-specific refinements.
\FloatBarrier

\begin{figure}[pos=h]
	\centering
	\includegraphics[width=.9\textwidth]{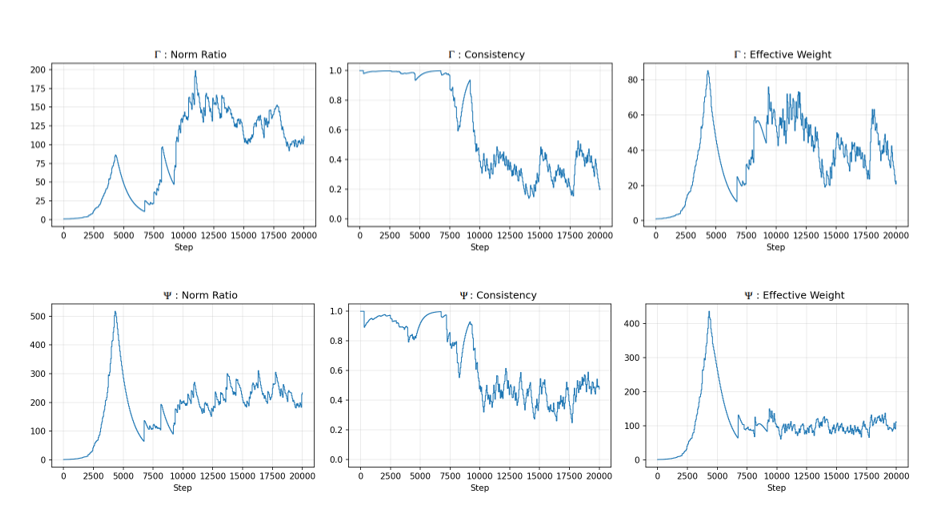}
	\caption{Progression of $R_k$, $C_k$, and $w_k$ during training for the Inverse Heat problem. The values for $C_k$ drop in the second half of training, and effectively reduce $w_k$. For readability, we have only included one set of training curves, as all 5 sets of training curves are qualitatively similar.}
	\label{FIG:HeatInv_adaptive}
\end{figure}

\begin{figure}[pos=h]
	\centering
	\includegraphics[width=.9\textwidth]{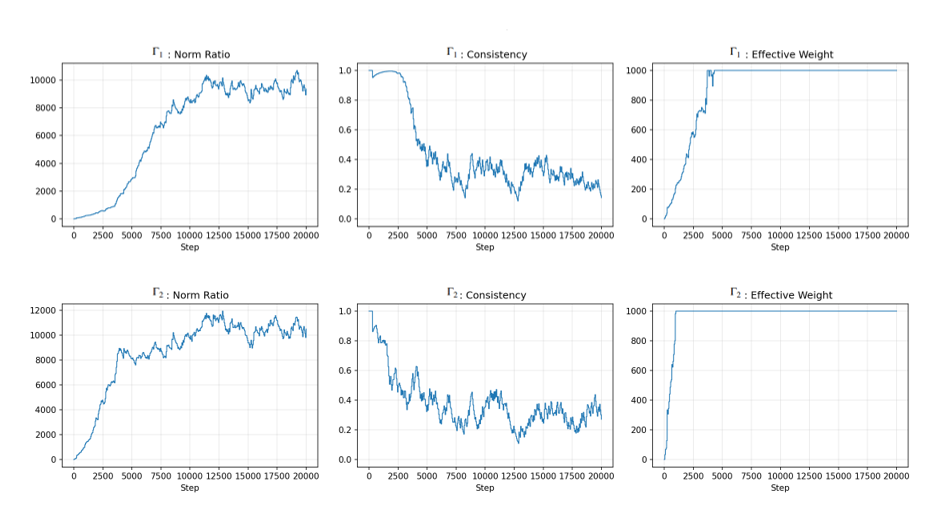}
	\caption{Progression of $R_k$, $C_k$, and $w_k$ during training for the 2D Poisson-Boltzmann problem. The values for $R_k$ are consistently large enough that $C_k$ cannot suppress $w_k$ below $w_{\max}$. For readability, we have only included one set of training curves, as all 5 sets of training curves are qualitatively similar.}
	\label{FIG:2DPB_adaptive}
\end{figure}

To illustrate cases where $C_k$ effectively complements $R_k$, and when it does not, we show example $R_k$, $C_k$, and $w_k$ training curves for the Inverse Heat problem (see Figure \ref{FIG:HeatInv_adaptive}) and the 2D Poisson-Boltzmann problem (see Figure \ref{FIG:2DPB_adaptive}). In the former, we observe that for both the boundary and data-fitting terms, the consistency value is mostly near 1 in the first half of training, and then it is mostly below 0.6 in the second half of training. As the values for both norm-ratio terms are always above 1, this allows $C_k$ to effectively suppress $w_k$ when the signal is noisy. Thus, although the $R_k$ term alone already greatly improves performance over the Adam baseline (mean $\ell_2$RE of $0.0764\pm0.0098$ compared to $1.68\pm0.07$), the addition of $C_k$ nominally improves it further ($\ell_2\mathrm{RE}=0.0686\pm0.0082$). However, in the 2D Poisson-Boltzmann problem we observe $R_k$ values that exceed $10^4$. $C_k$ can only modulate the applied weight when $R_kC_k<w_{\max}$ and, although the $C_k$ values indicate noisy signals, it is insufficient to suppress $w_k$ below $w_{\max}$. Thus, although $R_k$ alone dominates the Adam baseline (mean $\ell_2$RE of $0.0257\pm0.0036$ compared to $0.610\pm0.038$), the addition of $C_k$ does not improve performance further ($\ell_2\mathrm{RE}=0.0289\pm0.0030$).

\FloatBarrier

\section{Conclusion}
\label{sect:conclusion}
This paper cast PINN loss balancing as an asymmetric multi-task optimisation problem and introduced GSPW, a general-purpose adaptive weighting scheme. No base weight specification is required, as GSPW determines the appropriate scale for each auxiliary loss automatically; furthermore, signal is distinguished from noise in auxiliary gradients in order to suppress auxiliary terms with erratic learning signals. To test out-of-the-box versatility, we evaluated GSPW alongside state-of-the-art adaptive loss balancing and resampling schemes (LRA \cite{wang_understanding_2021}, NTK \cite{wang_when_2022}, RAR \cite{lu_deepxde_2021, wu_comprehensive_2023}, and ReLoBRaLo \cite{bischof_multi-objective_2025}) with fixed hyperparameters on the PINNacle benchmark \cite{hao_pinnacle_2024}. GSPW attained the lowest mean $\ell_2$RE and the best average rank of all tested methods, and placed first on more problems than any other baseline, while requiring less than half the training compute time of the methods with comparable mean accuracy (LRA and NTK) with only a modest (6-36\%) training compute time overhead relative to the uniform-weighted baseline (for the tested network). However, we emphasise that these accuracy differences do not reach statistical significance on this suite as a whole; no method, GSPW included, could be separated globally (i.e., when pooling results from every problem in the suite) at $\alpha = 0.05$, and no method outperformed the uniform-weighted Adam baseline on every problem. Rather, while GSPW's per-problem error ratios favoured it against every baseline (with geometric means of $0.45$-$0.97$), its (out-of-the-box) gains are problem-dependent, combining order-of-magnitude improvements on a subset of problems with comparable accuracy elsewhere. Ablation over the two weighting signals showed the same structure; the norm-ratio calibration $R_k$ is the primary driver of accuracy, with its removal degrading several problems by an order of magnitude, whereas the consistency term $C_k$ contributes complementary, problem-specific refinements, and neither single-signal variant was globally statistically separable from the full method. GSPW's practical utility thus lies not in uniform superiority (which no scheme achieved), but in delivering accuracy at least on par with the strongest baseline (with fixed hyperparameters) at a fraction of their training compute cost, without non-convergent cases. We view this as a favourable accuracy/cost/robustness trade-off for practitioners who cannot tune weighting schemes per problem. Future work could examine adaptive role assignment, a priori characterisation of which methods are most suitable for specific problem classes, and the integration of GSPW with complementary pointwise schemes such as residual-based resampling.

\appendix
\section{Hyperparameters}
\label{app:hyperparams}
\begin{table}[width=.9\linewidth,cols=4,pos=h]
\caption{List of hyperparameters used in the Adam baseline method.}\label{tab:baseline_hyperparams}
\begin{tabular*}{\tblwidth}{@{} LLLLLLL@{} }
\toprule
Name & Role & Value \\
\midrule
$l$ & Number of hidden layers & 5 \\
$h$ & Number of neurons per hidden layer & 100 \\
$E$ & Number of training iterations & 20000 \\
$\eta$ & Learning rate & $10^{-3}$ \\
$\beta_1, \beta_2$ & Exponential decay rates for Adam's moment estimates & 0.9, 0.999 \\
\bottomrule
\end{tabular*}
\end{table}

\begin{table}[width=.9\linewidth,cols=4,pos=h]
\caption{List of hyperparameters used in the LRA method.}\label{tab:lra_hyperparams}
\begin{tabular*}{\tblwidth}{@{} LLLLLLL@{} }
\toprule
Name & Role & Value \\
\midrule
$\alpha$ & Exponential decay rate & 0.1 \\
\bottomrule
\end{tabular*}
\end{table}

\begin{table}[width=.9\linewidth,cols=4,pos=h]
\caption{List of hyperparameters used in the RAR method.}\label{tab:rar_hyperparams}
\begin{tabular*}{\tblwidth}{@{} LLLLLLL@{} }
\toprule
Name & Role & Value \\
\midrule
$N$ & Resampling frequency & 2000 iterations \\
\bottomrule
\end{tabular*}
\end{table}

\begin{table}[width=.9\linewidth,cols=4,pos=h]
\caption{List of hyperparameters used in the ReLoBRaLo method.}\label{tab:relobralo_hyperparams}
\begin{tabular*}{\tblwidth}{@{} LLLLLLL@{} }
\toprule
Name & Role & Value \\
\midrule
$\alpha$ & Exponential decay rate & 0.99 \\
$\tau$ & Temperature & 0.1 \\
$\rho$ & Saudade & 0.99 \\
\bottomrule
\end{tabular*}
\end{table}

\begin{table}[width=.9\linewidth,cols=4,pos=h]
\caption{List of hyperparameters used in the GSPW method.}\label{tab:gspw_hyperparams}
\begin{tabular*}{\tblwidth}{@{} LLLLLLL@{} }
\toprule
Name & Role & Value \\
\midrule
$n_s$ & Update frequency & 50 \\
$\beta_n$ & $R_k(t_n)$ gradient norm decay rate & 0.95 \\
$\beta_g$ & $R_k(t_n)$ gradient norm history decay rate & 0.95 \\
$\epsilon_r$ & $R_k(t_n)$ floor & 0.3 \\
$\beta_c$ & $C_k(t_n)$ decay rate & 0.90 \\
$N_0$ & $C_k(t_n)$ warm-up period & 5 \\
$\epsilon_c$ & $C_k(t_n)$ cosine floor & 0 \\
$w_{\min}$ & $w_k(t_n)$ floor & 0.01 \\
$w_{\max}$ & $w_k(t_n)$ ceiling & 1000 \\
$\epsilon$ & Global stabiliser & $10^{-8}$ \\
\bottomrule
\end{tabular*}
\end{table}

\clearpage
\begin{caslandscapepage}
\section{Full PINNacle results}
\label{app:results}
\begin{table}[width=.9\linewidth,cols=4,pos=h]
\caption{Comparison of $\ell_2$RE against the reference solution on the PINNacle benchmark. The mean of five runs is reported for each loss balancing scheme for each benchmark PDE and the standard deviation of the 5 runs is in brackets. Best results are in \textbf{bold}, and we do not bold any results if $\ell_2$RE of all methods are $>0.95$.}\label{tab:pinnacle_L2results}
\begin{tabular*}{\tblwidth}{@{} LLLLLLL@{} }
\toprule
PDE & Adam & LRA & NTK & RAR & ReLoBRaLo & GSPW \\
\midrule
Burgers 1D & 1.96e-2(3.09e-3) & 8.24e-2(1.13e-1) & 2.04e-2(7.05e-3) & 3.72e-2(6.47e-3) & 1.16e-1(1.95e-1) & \textbf{1.46e-2(1.73e-3)} \\
Burgers 2D & 5.10e-1(1.29e-2) & 4.66e-1(1.51e-2) & \textbf{4.60e-1(6.04e-3)} & 5.09e-1(8.07e-3) & 5.57e-1(1.92e-2) & 5.16e-1(4.98e-3) \\
Poisson 2D Classic & 7.12e-1(1.62e-2) & 2.68e-2(1.03e-2) & \textbf{1.69e-2(5.55e-3)} & 7.05e-1(6.28e-3) & 6.62e-1(4.99e-2) & 6.76e-1(2.44e-2) \\
Poisson-Boltzmann 2D & 6.10e-1(3.77e-2) & 4.12e-2(9.17e-3) & \textbf{1.36e-2(6.55e-3)} & 6.19e-1(2.92e-2) & 6.26e-1(3.69e-2) & 2.89e-2(3.03e-3) \\
Poisson 3D Complex Geometry & 5.23e-1(2.25e-2) & 1.09e-1(3.35e-2) & 9.47e-1(4.90e-4) & 5.52e-1(2.20e-2) & 5.60e-1(1.86e-2) & \textbf{5.34e-2(5.04e-3)} \\
Poisson 2D Many Area & 6.40e-1(2.22e-2) & 7.57e-1(2.75e-2) & 7.42e-1(2.24e-2) & 6.50e-1(2.16e-2) & \textbf{5.70e-1(1.41e-1)} & 6.38e-1(2.56e-2) \\
Heat 2D Varying Coefficients & 9.44e-1(5.83e-2) & 2.11e-1(5.34e-3) & \textbf{2.08e-1(1.06e-2)} & 9.65e-1(8.93e-2) & 8.03e-1(1.26e-1) & 2.12e-1(5.20e-3) \\
Heat 2D Multi-Scale & 6.30e-2(3.81e-2) & 5.38e-2(6.76e-3) & 6.77e-2(2.74e-2) & 8.65e-2(4.82e-2) & \textbf{4.43e-2(2.39e-2)} & 4.63e-2(1.05e-2) \\
Heat 2D Complex Geometry & 2.65e-2(2.71e-3) & 1.26e-1(6.78e-3) & 1.03e-1(1.83e-2) & \textbf{2.62e-2(4.44e-3)} & 4.27e-2(2.41e-2) & 7.95e-2(1.64e-2) \\
Heat 2D Long Time & 9.99e-1(1.88e-4) & 9.99e-1(7.89e-5) & 9.99e-1(5.45e-4) & 9.99e-1(4.22e-5) & 9.99e-1(1.58e-4) & 1.17e0(3.40e-1) \\
Navier-Stokes Lid-Driven & 6.00e-2(6.57e-3) & NaN & 2.55e-1(7.14e-2) & 5.63e-2(1.21e-2) & 1.21e0(5.39e-1) & \textbf{4.71e-2(1.42e-2)} \\
Navier-Stokes Back Step & 1.30e-1(8.66e-3) & 3.51e-1(1.70e-2) & 3.00e-1(7.00e-3) & \textbf{1.23e-1(8.39e-3)} & 2.14e-1(3.08e-2) & 1.36e-1(4.78e-3) \\
Navier-Stokes Long Time & 9.95e-1(4.96e-4) & 9.99e-1(3.84e-4) & 9.98e-1(1.02e-3) & 9.95e-1(1.90e-3) & 1.00e0(1.61e-4) & 9.97e-1(7.31e-4) \\
Wave 1D & 5.80e-1(5.72e-2) & 3.68e-1(4.65e-2) & 1.18e-1(1.19e-2) & 5.63e-1(2.52e-2) & 9.09e-1(2.04e-1) & \textbf{6.24e-2(2.04e-2)} \\
Wave 2D Heterogeneous & 1.65e0(3.93e-1) & 1.56e0(1.94e-1) & 1.52e0(4.42e-1) & 1.26e0(2.90e-1) & 1.56e0(4.59e-1) & 1.75e0(9.80e-1) \\
Wave 2D Long Time & 1.41e0(1.92e-1) & 1.03e0(2.63e-2) & 1.02e0(2.48e-2) & 1.54e0(1.19e-2) & 1.02e0(6.12e-3) & 1.07e0(7.23e-2) \\
Kuramoto Sivashinsky & 1.01e0(4.59e-3) & 9.60e-1(2.22e-3) & 9.62e-1(2.99e-3) & 1.01e0(2.17e-3) & 9.78e-1(5.54e-3) & 9.63e-1(1.34e-3) \\
Gray Scott & 9.55e-2(3.58e-3) & 1.14e-1(4.10e-2) & 3.51e-1(1.80e-1) & 1.43e-1(9.71e-2) & 2.07e-1(1.09e-1) & \textbf{9.44e-2(8.51e-4)} \\
Poisson N-Dimensional & 3.46e-3(4.17e-3) & \textbf{1.88e-4(9.95e-5)} & 1.02e-3(1.02e-3) & 3.55e-3(2.51e-3) & 1.46e-3(4.13e-5) & 1.34e-3(8.02e-4) \\
Heat N-Dimensional & 6.20e-3(2.77e-3) & 1.56e-3(4.88e-4) & 4.31e-3(1.71e-3) & 4.60e-3(2.84e-3) & 1.44e-3(1.21e-3) & \textbf{1.33e-3(7.69e-4)} \\
Poisson Inverse & \textbf{8.40e-2(7.30e-3)} & 1.72e-1(1.52e-2) & 1.93e-1(9.23e-3) & 9.32e-2(5.19e-3) & 9.24e-2(3.02e-2) & 1.81e-1(1.36e-2) \\
Heat Inverse & 1.68e0(6.82e-2) & \textbf{5.34e-2(3.76e-3)} & 9.78e-2(1.47e-2) & 1.57e0(6.04e-2) & 1.52e0(6.69e-1) & 6.86e-2(8.22e-3) \\
\bottomrule
\end{tabular*}
\end{table}

\end{caslandscapepage}
\clearpage

\clearpage
\begin{caslandscapepage}

\begin{table}[width=.9\linewidth,cols=4,pos=h]
\caption{Comparison of mean squared error ($MSE = \frac{1}{n}\sum_{i=1}^n(y_i-y_i^{\prime})^2$) against the reference solution on the PINNacle benchmark. The mean of five runs is reported for each loss balancing scheme for each benchmark PDE and the standard deviation of the 5 runs is in brackets. Best results are in \textbf{bold}, and we do not bold any results if $\ell_2$RE of all methods are $>0.95$.}\label{tab:pinnacle_MSEresults}
\begin{tabular*}{\tblwidth}{@{} LLLLLLL@{} }
\toprule
PDE & Adam & LRA & NTK & RAR & ReLoBRaLo & GSPW \\
\midrule
Burgers 1D & 1.46e-4(4.45e-5) & 7.29e-3(1.39e-2) & 1.73e-4(1.23e-4) & 5.29e-4(1.62e-4) & 1.91e-2(3.78e-2) & \textbf{8.05e-5(1.99e-5)} \\
Burgers 2D & 2.18e-1(1.09e-2) & 1.82e-1(1.18e-2) & \textbf{1.77e-1(4.66e-3)} & 2.17e-1(6.90e-3) & 2.60e-1(1.84e-2) & 2.23e-1(4.29e-3) \\
Poisson 2D Classic & 1.24e-1(5.59e-3) & 2.01e-4(1.49e-4) & \textbf{7.70e-5(4.63e-5)} & 1.21e-1(2.16e-3) & 1.07e-1(1.64e-2) & 1.12e-1(8.02e-3) \\
Poisson-Boltzmann 2D & 1.17e-1(1.44e-2) & 5.61e-4(2.71e-4) & \textbf{7.20e-5(6.17e-5)} & 1.21e-1(1.12e-2) & 1.24e-1(1.40e-2) & 2.66e-4(5.54e-5) \\
Poisson 3D Complex Geometry & 2.30e-2(1.94e-3) & 1.10e-3(7.07e-4) & 7.54e-2(7.81e-5) & 2.56e-2(2.02e-3) & 2.64e-2(1.78e-3) & \textbf{2.42e-4(4.74e-5)} \\
Poisson 2D Many Area & 2.76e0(1.92e-1) & 3.87e0(2.85e-1) & 3.72e0(2.25e-1) & 2.85e0(1.88e-1) & \textbf{2.33e0(1.23e0)} & 2.75e0(2.25e-1) \\
Heat 2D Varying Coefficients & 3.51e-2(4.28e-3) & 1.75e-3(8.78e-5) & \textbf{1.71e-3(1.75e-4)} & 3.69e-2(7.14e-3) & 2.60e-2(7.50e-3) & 1.77e-3(8.71e-5) \\
Heat 2D Multi-Scale & 1.69e-4(1.64e-4) & 9.12e-5(2.27e-5) & 1.66e-4(1.14e-4) & 3.05e-4(2.93e-4) & 7.88e-5(8.72e-5) & \textbf{7.00e-5(3.02e-5)} \\
Heat 2D Complex Geometry & 1.05e-3(2.16e-4) & 2.35e-2(2.54e-3) & 1.64e-2(5.68e-3) & \textbf{1.05e-3(3.46e-4)} & 3.57e-3(3.68e-3) & 9.80e-3(3.73e-3) \\
Heat 2D Long Time & 1.13e0(4.27e-4) & 1.14e0(1.79e-4) & 1.14e0(1.24e-3) & 1.14e0(9.58e-5) & 1.14e0(3.59e-4) & 1.68e0(1.10e0) \\
Navier-Stokes Lid-Driven & 6.91e-5(1.47e-5) & NaN & 1.33e-3(7.25e-4) & 6.29e-5(2.71e-5) & 3.33e-2(3.02e-2) & \textbf{4.58e-5(3.02e-5)} \\
Navier-Stokes Back Step & 8.32e-4(1.06e-4) & 6.04e-3(5.96e-4) & 4.40e-3(2.05e-4) & \textbf{7.43e-4(1.03e-4)} & 2.29e-3(6.98e-4) & 9.11e-4(6.41e-5) \\
Navier-Stokes Long Time & 5.05e2(5.04e-1) & 5.10e2(3.92e-1) & 5.08e2(1.04e0) & 5.05e2(1.93e0) & 5.10e2(1.64e-1) & 5.07e2(7.44e-1) \\
Wave 1D & 1.06e-1(2.10e-2) & 4.29e-2(1.08e-2) & 4.43e-3(8.59e-4) & 9.91e-2(8.86e-3) & 2.71e-1(1.10e-1) & \textbf{1.35e-3(6.89e-4)} \\
Wave 2D Heterogeneous & 1.35e-1(5.95e-2) & 1.15e-1(2.80e-2) & 1.16e-1(6.39e-2) & 7.74e-2(3.45e-2) & 1.23e-1(7.17e-2) & 1.87e-1(2.04e-1) \\
Wave 2D Long Time & 1.44e5(3.44e4) & 7.49e4(3.88e3) & 7.39e4(3.63e3) & 1.67e5(2.58e3) & 7.28e4(8.77e2) & 8.04e4(1.13e4) \\
Kuramoto Sivashinsky & 1.16e0(1.06e-2) & 1.05e0(4.86e-3) & 1.05e0(6.55e-3) & 1.16e0(4.99e-3) & 1.09e0(1.24e-2) & 1.06e0(2.93e-3) \\
Gray Scott & 4.50e-3(3.46e-4) & 7.25e-3(5.86e-3) & 7.63e-2(5.56e-2) & 1.47e-2(2.06e-2) & 2.69e-2(2.36e-2) & \textbf{4.38e-3(7.94e-5)} \\
Poisson N-Dimensional & 3.23e-4(5.99e-4) & \textbf{4.98e-7(5.59e-7)} & 2.28e-5(3.84e-5) & 2.08e-4(2.87e-4) & 2.35e-5(1.33e-6) & 2.68e-5(2.99e-5) \\
Heat N-Dimensional & 3.19e-4(2.24e-4) & 1.86e-5(1.12e-5) & 1.49e-4(9.69e-5) & 2.02e-4(1.99e-4) & 2.46e-5(3.81e-5) & \textbf{1.64e-5(1.78e-5)} \\
Poisson Inverse & \textbf{1.60e-3(2.74e-4)} & 6.71e-3(1.15e-3) & 8.43e-3(8.30e-4) & 1.96e-3(2.21e-4) & 2.13e-3(1.56e-3) & 7.40e-3(1.06e-3) \\
Heat Inverse & 6.21e0(5.08e-1) & \textbf{6.30e-3(8.61e-4)} & 2.15e-2(6.56e-3) & 5.44e0(4.27e-1) & 6.05e0(3.09e0) & 1.05e-2(2.54e-3) \\
\bottomrule
\end{tabular*}
\end{table}

\end{caslandscapepage}
\clearpage

\clearpage
\begin{caslandscapepage}

\begin{table}[width=.9\linewidth,cols=4,pos=h]
\caption{Comparison of the maximum error ($mERR = \max |y_i-y_i^{\prime}|$) against the reference solution on the PINNacle benchmark. The mean of five runs is reported for each loss balancing scheme for each benchmark PDE and the standard deviation of the 5 runs is in brackets. Best results are in \textbf{bold}, and we do not bold any results if $\ell_2$RE of all methods are $>0.95$.} \label{tab:pinnacle_MXEresults}
\begin{tabular*}{\tblwidth}{@{} LLLLLLL@{} }
\toprule
PDE & Adam & LRA & NTK & RAR & ReLoBRaLo & GSPW\\
\midrule
Burgers 1D & 9.66e-2(2.39e-2) & 3.73e-1(5.13e-1) & 1.31e-1(6.03e-2) & 2.93e-1(6.69e-2) & 3.83e-1(5.62e-1) & \textbf{8.70e-2(5.15e-3)} \\
Burgers 2D & 4.27e0(2.49e-1) & 4.04e0(2.13e-1) & 4.17e0(3.19e-1) & 4.25e0(1.42e-1) & \textbf{3.98e0(1.05e-1)} & 4.31e0(1.07e-1) \\
Poisson 2D Classic & 9.04e-1(8.10e-2) & 6.33e-2(2.30e-2) & \textbf{3.29e-2(8.70e-3)} & 8.45e-1(9.91e-2) & 7.79e-1(1.05e-1) & 7.30e-1(3.87e-2) \\
Poisson-Boltzmann 2D & 1.65e0(1.59e-2) & 2.26e-1(2.58e-2) & \textbf{6.92e-2(3.40e-2)} & 1.66e0(9.98e-3) & 1.65e0(8.70e-3) & 1.57e-1(3.15e-2) \\
Poisson 3D Complex Geometry & 9.87e-1(5.43e-2) & \textbf{3.42e-1(3.28e-2)} & 1.12e0(7.29e-4) & 9.88e-1(3.06e-2) & 1.08e0(1.10e-1) & 3.67e-1(1.47e-2) \\
Poisson 2D Many Area & 4.91e0(2.32e-1) & 9.20e0(4.92e-1) & 9.65e0(1.20e-1) & 4.95e0(2.83e-1) & 5.43e0(1.85e0) & \textbf{4.53e0(1.72e-1)} \\
Heat 2D Varying Coefficients & 9.13e-1(5.59e-2) & 2.65e-1(8.89e-3) & 2.66e-1(8.03e-3) & 1.01e0(1.04e-1) & 8.25e-1(1.59e-1) & \textbf{2.60e-1(5.57e-3)} \\
Heat 2D Multi-Scale & 5.79e-2(2.61e-2) & 4.56e-2(3.92e-3) & 4.88e-2(1.49e-2) & 5.25e-2(2.19e-2) & \textbf{3.95e-2(9.48e-3)} & 4.19e-2(1.66e-2) \\
Heat 2D Complex Geometry & 8.36e-1(1.47e-2) & \textbf{6.41e-1(6.12e-2)} & 1.10e0(1.50e-1) & 9.07e-1(6.20e-2) & 8.75e-1(6.71e-2) & 1.21e0(2.01e-1) \\
Heat 2D Long Time & 1.84e0(2.11e-2) & 1.81e0(8.85e-3) & 1.83e0(3.21e-2) & 1.84e0(4.72e-3) & 1.84e0(1.02e-2) & 2.19e0(6.94e-1) \\
Navier-Stokes Lid-Driven & 2.21e-1(4.69e-3) & NaN & 2.84e-1(3.27e-2) & 2.18e-1(1.41e-3) & 7.54e-1(1.34e-1) & \textbf{2.13e-1(1.47e-2)} \\
Navier-Stokes Back Step & 2.11e-1(4.28e-3) & 4.89e-1(3.10e-2) & 3.10e-1(1.54e-2) & \textbf{2.04e-1(4.42e-3)} & 2.34e-1(2.75e-2) & 2.11e-1(1.84e-3) \\
Navier-Stokes Long Time & 1.17e2(5.44e-1) & 1.20e2(5.74e-1) & 1.19e2(4.73e-1) & 1.18e2(1.37e0) & 1.23e2(8.82e-2) & 1.18e2(7.65e-1) \\
Wave 1D & 9.33e-1(1.10e-1) & 5.77e-1(8.61e-2) & 2.45e-1(3.92e-2) & 8.80e-1(6.40e-2) & 1.38e0(2.74e-1) & \textbf{1.62e-1(7.36e-2)} \\
Wave 2D Heterogeneous & 2.02e0(6.23e-2) & 1.97e0(4.36e-2) & 1.97e0(8.42e-2) & 2.01e0(5.09e-2) & 1.76e0(8.26e-2) & 1.99e0(1.47e-1) \\
Wave 2D Long Time & 1.32e3(2.42e2) & 1.73e3(4.88e2) & 1.38e3(2.15e2) & 1.21e3(4.18e0) & 1.09e3(6.27e1) & 1.93e3(3.01e2) \\
Kuramoto Sivashinsky & 3.67e0(6.26e-2) & 3.51e0(1.12e-1) & 3.61e0(6.92e-2) & 3.69e0(9.50e-2) & 3.27e0(6.00e-2) & 3.39e0(4.92e-2) \\
Gray Scott & 9.83e-1(6.00e-4) & 9.83e-1(1.46e-4) & \textbf{9.08e-1(1.33e-1)} & 9.85e-1(4.90e-3) & 9.84e-1(1.56e-3) & 9.83e-1(9.44e-4) \\
Poisson N-Dimensional & 2.92e-2(1.78e-2) & \textbf{4.95e-3(2.65e-3)} & 8.69e-3(8.66e-3) & 2.31e-2(1.00e-2) & 1.82e-2(2.19e-3) & 1.57e-2(6.08e-3) \\
Heat N-Dimensional & 4.18e-2(1.08e-2) & 1.91e-2(5.39e-3) & 3.83e-2(1.50e-2) & 3.79e-2(1.66e-2) & \textbf{1.53e-2(8.15e-3)} & 1.68e-2(7.20e-3) \\
Poisson Inverse & 1.49e-1(1.03e-2) & 2.72e-1(4.64e-2) & 3.39e-1(6.00e-2) & \textbf{1.42e-1(1.25e-2)} & 1.69e-1(2.61e-2) & 3.28e-1(4.84e-2) \\
Heat Inverse & 8.99e0(4.66e-1) & \textbf{3.50e-1(2.28e-2)} & 6.78e-1(4.73e-2) & 8.59e0(2.70e-1) & 7.73e0(3.45e0) & 6.01e-1(1.49e-1) \\
\bottomrule
\end{tabular*}
\end{table}

\end{caslandscapepage}
\clearpage

\clearpage
\begin{caslandscapepage}

\begin{table}[width=.9\linewidth,cols=4,pos=h]
\caption{Comparison of the low-frequency band Fourier RMSE  ($fRMSE = \left( \sqrt{\sum_{k_{\min}}^{k_{\max}}| \mathcal{F}(\mathbf{y})-\mathcal{F}(\mathbf{y^{\prime}})|^2}\right)/(k_{\max}-k_{\min}+1)$, where $\mathcal{F}(\mathbf{y})$ denotes the Fourier transform of $\mathbf{y}$, and $k_{\min}$, $k_{\max}$ are chosen as per Hao et al. \cite{hao_pinnacle_2024}) against the reference solution on the PINNacle benchmark. The mean of five runs is reported for each loss balancing scheme for each benchmark PDE and the standard deviation of the 5 runs is in brackets. Best results are in \textbf{bold}, and we do not bold any results if $\ell_2$RE of all methods are $>0.95$.}\label{tab:pinnacle_fRMSElresults}
\begin{tabular*}{\tblwidth}{@{} LLLLLLL@{} }
\toprule
PDE & Adam & LRA & NTK & RAR & ReLoBRaLo & GSPW\\
\midrule
Burgers 1D & \textbf{2.14e-2(2.62e-2)} & 1.28e0(1.65e0) & 1.06e-1(1.25e-1) & 1.54e-1(2.26e-1) & 1.02e1(2.00e1) & 3.54e-2(6.43e-2) \\
Burgers 2D & 5.52e1(7.87e0) & 8.20e1(1.23e1) & 7.85e1(1.26e1) & 6.11e1(1.60e1) & 1.22e2(4.30e1) & \textbf{4.35e1(3.01e0)} \\
Poisson 2D Classic & NaN & NaN & NaN & NaN & NaN & NaN \\
Poisson-Boltzmann 2D & NaN & NaN & NaN & NaN & NaN & NaN \\
Poisson 3D Complex Geometry & NaN & NaN & NaN & NaN & NaN & NaN \\
Poisson 2D Many Area & \textbf{2.87e3(1.30e2)} & 8.97e3(1.04e3) & 7.10e3(1.63e3) & 2.95e3(2.75e2) & 4.35e3(3.40e3) & 2.94e3(1.90e2) \\
Heat 2D Varying Coefficients & 1.89e0(1.24e0) & \textbf{5.78e-2(5.36e-2)} & 2.52e-1(4.29e-1) & 1.39e0(6.75e-1) & 1.78e0(9.13e-1) & 1.79e-1(2.27e-1) \\
Heat 2D Multi-Scale & 4.70e-1(5.67e-1) & \textbf{4.66e-2(6.24e-2)} & 6.22e-1(7.44e-1) & 1.70e0(1.79e0) & 1.32e-1(2.04e-1) & 7.15e-2(7.11e-2) \\
Heat 2D Complex Geometry & NaN & NaN & NaN & NaN & NaN & NaN \\
Heat 2D Long Time & 2.70e1(5.35e-2) & 2.71e1(5.48e-2) & 2.70e1(1.18e-1) & 2.71e1(5.01e-2) & 2.70e1(9.25e-2) & 3.74e3(7.42e3) \\
Navier-Stokes Lid-Driven & 5.26e-2(2.66e-2) & NaN & 6.72e-1(3.53e-1) & 4.56e-2(4.20e-2) & 5.01e1(6.62e1) & \textbf{1.43e-2(1.54e-2)} \\
Navier-Stokes Back Step & NaN & NaN & NaN & NaN & NaN & NaN \\
Navier-Stokes Long Time & 2.07e5(4.70e2) & 2.05e5(2.86e2) & 2.07e5(3.13e2) & 2.07e5(4.07e2) & 2.05e5(5.61e2) & 2.09e5(1.40e2) \\
Wave 1D & 9.76e1(4.90e1) & 2.59e0(4.57e0) & \textbf{1.11e-1(3.65e-2)} & 7.71e1(1.90e1) & 5.74e2(3.47e2) & 8.80e-1(1.02e0) \\
Wave 2D Heterogeneous & 4.79e2(2.70e2) & 4.10e2(1.32e2) & 4.14e2(3.08e2) & 2.19e2(1.61e2) & 4.46e2(3.13e2) & 6.83e2(8.94e2) \\
Wave 2D Long Time & 4.74e8(2.37e8) & 1.30e6(1.05e6) & 1.69e6(1.79e6) & 6.35e8(1.69e7) & 1.64e6(1.09e6) & 1.84e6(2.22e6) \\
Kuramoto Sivashinsky & 2.86e2(5.38e1) & 1.12e1(8.26e0) & 7.74e0(4.87e0) & 2.59e2(7.15e0) & 6.51e0(5.71e0) & 6.67e1(1.86e1) \\
Gray Scott & 1.65e0(1.20e0) & 1.04e1(1.86e1) & 2.37e2(1.83e2) & 2.75e1(5.26e1) & 6.30e1(6.27e1) & \textbf{1.20e0(2.00e-1)} \\
Poisson N-Dimensional & NaN & NaN & NaN & NaN & NaN & NaN \\
Heat N-Dimensional & NaN & NaN & NaN & NaN & NaN & NaN \\
Poisson Inverse & \textbf{9.98e-1(2.12e-1)} & 4.54e0(5.62e-1) & 4.62e0(9.64e-1) & 1.38e0(2.47e-1) & 2.42e0(3.25e0) & 4.19e0(4.44e-1) \\
Heat Inverse & 7.67e3(2.03e3) & \textbf{1.51e0(1.02e0)} & 4.66e0(3.49e0) & 5.11e3(1.90e3) & 7.09e3(5.46e3) & 2.52e0(1.66e0) \\
\bottomrule
\end{tabular*}
\end{table}

\end{caslandscapepage}
\clearpage

\clearpage
\begin{caslandscapepage}

\begin{table}[width=.9\linewidth,cols=4,pos=h]
\caption{Comparison of the mid-frequency band Fourier RMSE against the reference solution on the PINNacle benchmark. The mean of five runs is reported for each loss balancing scheme for each benchmark PDE and the standard deviation of the 5 runs is in brackets. Best results are in \textbf{bold}, and we do not bold any results if $\ell_2$RE of all methods are $>0.95$.}\label{tab:pinnacle_fRMSEmresults}
\begin{tabular*}{\tblwidth}{@{} LLLLLLL@{} }
\toprule
PDE & Adam & LRA & NTK & RAR & ReLoBRaLo & GSPW\\
\midrule
Burgers 1D & 3.92e-5(5.32e-5) & 1.12e-3(1.88e-3) & 3.35e-4(6.45e-4) & 4.43e-5(2.72e-5) & 9.89e-3(1.98e-2) & \textbf{3.04e-5(4.27e-5)} \\
Burgers 2D & 3.50e-1(1.86e-2) & 2.16e-1(3.00e-2) & \textbf{2.13e-1(4.98e-2)} & 3.49e-1(2.20e-2) & 3.31e-1(1.40e-2) & 3.27e-1(7.33e-3) \\
Poisson 2D Classic & NaN & NaN & NaN & NaN & NaN & NaN \\
Poisson-Boltzmann 2D & NaN & NaN & NaN & NaN & NaN & NaN \\
Poisson 3D Complex Geometry & NaN & NaN & NaN & NaN & NaN & NaN \\
Poisson 2D Many Area & 1.19e1(1.80e0) & 1.67e1(2.49e0) & 1.40e1(2.35e0) & 1.20e1(1.32e0) & 1.20e1(3.58e0) & \textbf{8.66e0(2.85e0)} \\
Heat 2D Varying Coefficients & 1.11e-1(6.65e-2) & \textbf{1.41e-3(6.05e-4)} & 2.84e-3(3.60e-3) & 9.96e-2(7.26e-2) & 1.08e-1(6.94e-2) & 3.76e-3(4.27e-3) \\
Heat 2D Multi-Scale & \textbf{3.06e-5(2.00e-5)} & 9.56e-5(4.77e-5) & 7.73e-5(6.29e-5) & 1.56e-4(1.76e-4) & 5.08e-5(3.72e-5) & 4.69e-5(4.74e-5) \\
Heat 2D Complex Geometry & NaN & NaN & NaN & NaN & NaN & NaN \\
Heat 2D Long Time & 1.59e2(7.67e-2) & 1.59e2(1.02e-1) & 1.59e2(1.86e-1) & 1.59e2(1.31e-1) & 1.59e2(1.35e-1) & 1.59e2(1.43e0) \\
Navier-Stokes Lid-Driven & 1.92e-4(1.47e-4) & NaN & 3.65e-3(1.71e-3) & 3.82e-4(2.82e-4) & 4.87e-1(2.43e-1) & \textbf{2.24e-5(9.56e-6)} \\
Navier-Stokes Back Step & NaN & NaN & NaN & NaN & NaN & NaN \\
Navier-Stokes Long Time & 8.91e-3(1.46e-3) & 2.86e-2(3.63e-3) & 2.04e-2(2.93e-3) & 9.47e-3(7.75e-4) & 2.77e-2(1.61e-3) & 1.11e-2(2.01e-3) \\
Wave 1D & 1.07e0(4.94e-1) & \textbf{2.70e-2(3.93e-2)} & 3.04e-2(1.09e-2) & 8.23e-1(3.71e-1) & 1.73e0(1.16e0) & 2.79e-2(2.13e-2) \\
Wave 2D Heterogeneous & 9.93e-4(4.18e-4) & 1.35e-3(5.57e-4) & 9.48e-4(3.75e-4) & 7.08e-4(1.58e-4) & 1.25e-3(9.65e-4) & 2.65e-3(1.56e-3) \\
Wave 2D Long Time & 1.43e4(2.71e4) & 5.28e5(6.60e5) & 1.41e5(2.32e5) & 7.19e2(5.27e1) & 6.53e4(5.34e4) & 3.04e5(2.41e5) \\
Kuramoto Sivashinsky & 4.99e-2(1.41e-2) & 5.59e-2(5.05e-2) & 4.29e-2(2.84e-2) & 5.72e-2(8.09e-3) & 1.07e-1(4.87e-2) & 3.89e-1(1.33e-1) \\
Gray Scott & 5.48e-1(2.74e-3) & \textbf{5.43e-1(7.59e-3)} & 5.53e-1(1.17e-2) & 5.47e-1(3.66e-3) & \textbf{5.43e-1(8.72e-3)} & 5.46e-1(7.20e-3) \\
Poisson N-Dimensional & NaN & NaN & NaN & NaN & NaN & NaN \\
Heat N-Dimensional & NaN & NaN & NaN & NaN & NaN & NaN \\
Poisson Inverse & 4.75e-2(9.21e-3) & 1.19e-2(3.55e-3) & 5.23e-2(3.65e-2) & 4.01e-2(4.40e-3) & 3.99e-2(7.30e-3) & \textbf{1.07e-2(2.53e-3)} \\
Heat Inverse & 3.81e0(1.23e0) & \textbf{9.68e-3(4.20e-3)} & 1.72e-2(1.21e-2) & 2.12e0(1.55e0) & 2.90e0(3.13e0) & 3.45e-2(3.63e-2) \\
\bottomrule
\end{tabular*}
\end{table}

\end{caslandscapepage}
\clearpage

\clearpage
\begin{caslandscapepage}

\begin{table}[width=.9\linewidth,cols=4,pos=h]
\caption{Comparison of the high-frequency band Fourier RMSE against the reference solution on the PINNacle benchmark. The mean of five runs is reported for each loss balancing scheme for each benchmark PDE and the standard deviation of the 5 runs is in brackets. Best results are in \textbf{bold}, and we do not bold any results if $\ell_2$RE of all methods are $>0.95$.}\label{tab:pinnacle_fRMSEhresults}
\begin{tabular*}{\tblwidth}{@{} LLLLLLL@{} }
\toprule
PDE & Adam & LRA & NTK & RAR & ReLoBRaLo & GSPW\\
\midrule
Burgers 1D & 1.26e-4(4.18e-5) & 6.69e-3(1.30e-2) & 1.23e-4(7.58e-5) & 3.89e-4(1.46e-4) & 1.77e-2(3.52e-2) & \textbf{6.45e-5(1.07e-5)} \\
Burgers 2D & 6.47e-2(3.93e-3) & \textbf{5.48e-2(3.08e-3)} & 5.51e-2(9.91e-4) & 6.37e-2(3.30e-3) & 7.09e-2(2.63e-3) & 6.74e-2(1.56e-3) \\
Poisson 2D Classic & NaN & NaN & NaN & NaN & NaN & NaN \\
Poisson-Boltzmann 2D & NaN & NaN & NaN & NaN & NaN & NaN \\
Poisson 3D Complex Geometry & NaN & NaN & NaN & NaN & NaN & NaN \\
Poisson 2D Many Area & 1.85e0(1.94e-1) & 1.92e0(3.88e-1) & 2.23e0(1.72e-1) & 1.91e0(1.61e-1) & \textbf{1.18e0(5.80e-1)} & 1.93e0(2.49e-1) \\
Heat 2D Varying Coefficients & 3.19e-2(3.96e-3) & 1.90e-3(8.20e-5) & \textbf{1.86e-3(1.21e-4)} & 3.42e-2(6.99e-3) & 2.31e-2(6.86e-3) & 1.93e-3(6.42e-5) \\
Heat 2D Multi-Scale & 7.47e-5(5.83e-5) & 6.17e-5(1.09e-5) & 6.56e-5(3.47e-5) & \textbf{3.51e-5(1.31e-5)} & 5.66e-5(6.00e-5) & 4.51e-5(1.86e-5) \\
Heat 2D Complex Geometry & NaN & NaN & NaN & NaN & NaN & NaN \\
Heat 2D Long Time & 7.72e-1(3.64e-4) & 7.73e-1(2.22e-4) & 7.72e-1(1.04e-3) & 7.72e-1(9.12e-5) & 7.72e-1(3.44e-4) & 7.99e-1(5.52e-2) \\
Navier-Stokes Lid-Driven & 4.40e-6(3.86e-7) & NaN & 4.19e-4(2.26e-4) & \textbf{4.21e-6(9.00e-7)} & 2.83e-3(5.43e-4) & 8.74e-6(8.92e-6) \\
Navier-Stokes Back Step & NaN & NaN & NaN & NaN & NaN & NaN \\
Navier-Stokes Long Time & 1.08e2(1.41e-1) & 1.10e2(1.62e-1) & 1.09e2(3.01e-1) & 1.09e2(5.36e-1) & 1.10e2(1.24e-1) & 1.09e2(2.18e-1) \\
Wave 1D & 6.99e-2(4.52e-3) & 3.99e-2(9.07e-3) & 4.12e-3(8.02e-4) & 6.99e-2(3.56e-3) & 9.54e-2(1.48e-2) & \textbf{1.08e-3(5.18e-4)} \\
Wave 2D Heterogeneous & 4.99e-2(1.51e-2) & 4.24e-2(6.53e-3) & 4.28e-2(1.38e-2) & 3.53e-2(8.19e-3) & 4.34e-2(2.01e-2) & 6.80e-2(5.64e-2) \\
Wave 2D Long Time & 7.39e4(1.67e3) & 7.65e4(3.61e3) & 7.59e4(3.55e3) & 7.31e4(6.37e0) & 7.50e4(9.18e2) & 8.22e4(1.09e4) \\
Kuramoto Sivashinsky & 1.12e0(3.68e-3) & 1.05e0(5.06e-3) & 1.05e0(5.92e-3) & 1.12e0(3.88e-3) & 1.09e0(1.15e-2) & 1.05e0(4.89e-3) \\
Gray Scott & \textbf{1.11e-3(6.99e-6)} & 1.20e-3(1.82e-4) & 1.13e-3(4.57e-5) & 2.31e-3(2.40e-3) & 3.13e-3(2.46e-3) & 1.12e-3(1.22e-5) \\
Poisson N-Dimensional & NaN & NaN & NaN & NaN & NaN & NaN \\
Heat N-Dimensional & NaN & NaN & NaN & NaN & NaN & NaN \\
Poisson Inverse & \textbf{4.73e-4(8.61e-5)} & 1.79e-3(3.93e-4) & 2.55e-3(2.49e-4) & 5.36e-4(6.41e-5) & 5.07e-4(1.88e-4) & 2.22e-3(4.78e-4) \\
Heat Inverse & 1.00e0(6.79e-1) & \textbf{2.43e-3(5.37e-4)} & 8.15e-3(2.29e-3) & 1.37e0(7.67e-1) & 1.20e0(1.09e0) & 3.81e-3(9.03e-4) \\
\bottomrule
\end{tabular*}
\end{table}

\end{caslandscapepage}
\clearpage

\clearpage
\begin{caslandscapepage}

\begin{table}[width=.9\linewidth,cols=4,pos=h]
\caption{Comparison of wall-clock run time (in seconds) on the PINNacle benchmark. The mean of five runs is reported for each loss balancing scheme for each benchmark PDE and the standard deviation of the 5 runs is in brackets. ``-'' denotes an experiment which did not converge.}
\begin{tabular*}{\tblwidth}{@{} LLLLLLL@{} }
\toprule
PDE & Adam & LRA & NTK & RAR & ReLoBRaLo & GSPW\\
\midrule
Burgers 1D & 8.86e1(1.06e0) & 2.40e2(1.57e0) & 2.12e2(1.39e0) & 8.82e1(9.30e-1) & 1.00e2(1.47e0) & 1.18e2(1.42e0) \\
Burgers 2D & 7.12e2(3.59e-1) & 4.29e3(5.28e0) & 1.90e3(2.48e0) & 7.13e2(4.28e-1) & 7.19e2(9.52e-1) & 7.96e2(5.35e-1) \\
Poisson 2D Classic & 1.15e2(9.05e-1) & 3.14e2(3.08e0) & 2.82e2(2.44e0) & 1.15e2(1.23e0) & 1.28e2(1.57e0) & 1.52e2(2.37e-1) \\
Poisson-Boltzmann 2D & 1.23e2(1.03e0) & 3.37e2(3.75e0) & 3.04e2(3.43e0) & 1.23e2(1.50e0) & 1.36e2(1.84e0) & 1.62e2(2.98e-1) \\
Poisson 3D Complex Geometry & 2.87e2(4.37e-1) & 6.95e2(1.08e0) & 7.53e2(1.50e0) & 2.87e2(6.67e-1) & 2.95e2(1.19e0) & 3.07e2(5.84e-1) \\
Poisson 2D Many Area & 1.18e2(9.37e-1) & 2.56e2(2.32e0) & 2.90e2(2.96e0) & 1.18e2(1.39e0) & 1.30e2(1.65e0) & 1.53e2(5.16e-1) \\
Heat 2D Varying Coefficients & 2.75e2(5.60e-1) & 8.48e2(1.17e0) & 7.27e2(1.27e0) & 2.76e2(7.97e-1) & 2.84e2(1.20e0) & 2.98e2(4.33e-1) \\
Heat 2D Multi-Scale & 2.64e2(4.00e-1) & 8.30e2(1.96e0) & 6.96e2(1.84e0) & 2.65e2(6.55e-1) & 2.73e2(6.73e-1) & 2.85e2(1.05e0) \\
Heat 2D Complex Geometry & 2.71e2(1.89e-1) & 1.23e3(2.33e0) & 7.09e2(3.04e0) & 2.72e2(4.88e-1) & 2.80e2(1.18e0) & 3.01e2(3.40e-1) \\
Heat 2D Long Time & 2.71e2(3.39e-1) & 8.50e2(2.29e0) & 7.14e2(2.27e0) & 2.72e2(6.42e-1) & 2.80e2(1.38e0) & 2.95e2(1.17e0) \\
Navier-Stokes Lid-Driven & 2.23e2(3.30e-1) & - & 5.66e2(5.86e0) & 2.24e2(7.81e-1) & 2.39e2(2.80e0) & 3.03e2(1.38e0) \\
Navier-Stokes Back Step & 2.23e2(7.00e-1) & 1.02e3(5.70e0) & 5.64e2(6.60e0) & 2.23e2(5.37e-1) & 2.38e2(2.79e0) & 3.01e2(7.65e-1) \\
Navier-Stokes Long Time & 7.18e2(1.23e0) & 5.32e3(6.61e0) & 1.90e3(1.78e0) & 7.19e2(9.48e-1) & 7.23e2(1.67e0) & 8.24e2(7.56e-1) \\
Wave 1D & 1.20e2(3.21e-1) & 3.96e2(3.47e0) & 2.93e2(9.81e-1) & 1.20e2(8.81e-1) & 1.33e2(1.55e0) & 1.60e2(6.31e-1) \\
Wave 2D Heterogeneous & 2.84e2(1.72e-1) & 1.07e3(1.73e0) & 7.52e2(4.31e0) & 2.85e2(2.65e-1) & 2.94e2(1.41e0) & 3.14e2(1.35e0) \\
Wave 2D Long Time & 3.50e2(1.36e-1) & 1.10e3(6.53e-1) & 9.29e2(8.99e-1) & 3.51e2(7.90e-2) & 3.59e2(8.62e-1) & 3.75e2(4.64e-1) \\
Kuramoto Sivashinsky & 3.68e2(3.60e-1) & 8.27e2(5.85e0) & 9.53e2(3.33e0) & 3.67e2(7.04e-1) & 3.83e2(3.95e0) & 4.71e2(2.15e0) \\
Gray Scott & 5.53e2(3.24e-1) & 1.71e3(1.78e0) & 1.40e3(4.45e0) & 5.54e2(2.31e-1) & 5.61e2(1.66e0) & 5.84e2(7.55e-1) \\
Poisson N-Dimensional & 4.10e2(2.52e-1) & 9.97e2(1.63e0) & 1.10e3(1.65e0) & 4.11e2(4.25e-1) & 4.19e2(1.36e0) & 4.33e2(5.75e-1) \\
Heat N-Dimensional & 5.41e2(4.16e-1) & 1.70e3(1.05e0) & 1.45e3(3.06e0) & 5.42e2(5.63e-1) & 5.49e2(1.50e0) & 5.74e2(7.02e-1) \\
Poisson Inverse & 1.52e2(5.49e-1) & 4.18e2(4.86e0) & 3.80e2(6.06e0) & 1.52e2(3.85e-1) & 1.65e2(2.21e0) & 1.99e2(4.56e-1) \\
Heat Inverse & 2.71e2(3.33e-1) & 8.45e2(4.39e0) & 7.04e2(1.01e0) & 2.71e2(1.95e-1) & 2.79e2(1.17e0) & 2.96e2(1.09e0) \\
\bottomrule
\end{tabular*}
\end{table}

\end{caslandscapepage}

\printcredits

\DataAvailability{
Data and code can be found at https://github.com/BenDuffus/GSPW.
}

\AIDeclaration{
During the preparation of this work, the authors used Claude to summarise research literature in preparation for manuscript writing, and for improving improving language, clarity, and readability of text written by the authors. After using this tool, the authors reviewed and edited the content as needed and take full responsibility for the content of the published article.
}

\Acknowledgements{This project is made possible by CSIRO’s Next Generation Artificial Intelligence Graduates Program [GA221787] funded by the Australian Government.}

\InterestsDeclaration{
The authors declare that they have no known competing financial interests or personal relationships that could have influenced this work.
}

\bibliographystyle{cas-model2-names}

\bibliography{cas-refs}

\end{document}